\RequirePackage{fix-cm}
\documentclass[11pt]{article}

\usepackage[final]{acl}

\usepackage{times}
\usepackage{latexsym}

\usepackage[T1]{fontenc}

\usepackage{microtype}
\usepackage{inconsolata}
\usepackage{graphicx}
\graphicspath{{fig/}{paperfig/}{./}{overleaf_en/fig/}}

\usepackage{amsmath,amssymb}
\usepackage{booktabs}
\usepackage{array}
\usepackage{multirow}
\usepackage{enumitem}
\usepackage{algorithm}
\usepackage{algpseudocode}
\usepackage{longtable}
\usepackage{placeins}
\definecolor{CProj}{HTML}{0F4D92}
\definecolor{CAttn}{HTML}{B64342}
\definecolor{CPos} {HTML}{C77400}
\definecolor{CFfn} {HTML}{3A7D44}
\definecolor{CHead}{HTML}{6B3FA0}
\definecolor{CRout}{HTML}{00707A}
\newcommand{\pr}[1]{\textcolor{CProj}{#1}}
\newcommand{\at}[1]{\textcolor{CAttn}{#1}}
\newcommand{\po}[1]{\textcolor{CPos}{#1}}
\newcommand{\fn}[1]{\textcolor{CFfn}{#1}}
\newcommand{\hd}[1]{\textcolor{CHead}{#1}}
\newcommand{\ro}[1]{\textcolor{CRout}{#1}}
\usepackage{tikz}
\usetikzlibrary{arrows.meta,positioning,fit,backgrounds}

\newcommand{\ours}{\textsc{EfficientEval}}

\title{EfficientEval: Cost-Aware Pre-Call Routing of Factuality Verifiers for Summary Evaluation}

\author{
  Zeyu Wang$^{1}$ \quad
  Guanghua Wang$^{1}$\thanks{Corresponding author.} \quad
  Kuan Huang$^{1}$ \quad
  Xiao Li$^{2}$ \\
  $^{1}$Kean University, USA \\
  $^{2}$Santa Clara University, USA \\
  \texttt{\{wangzeyu, guanghua.wang, kuan.huang\}@kean.edu} \\
  \texttt{xli18@scu.edu}
}

\begin{document}
\maketitle

\begin{abstract}
Offline factuality verification checks each generated summary against its
source, so per-summary latency accumulates across large collections.
Automatic factuality verifiers differ substantially in accuracy, latency, and
failure modes, yet evaluation pipelines typically rely on a single verifier
or incur verification cost before deciding whether to escalate. We introduce
\ours{}, a cost-aware pre-call routing framework that selects exactly one
factuality verifier before any verifier is executed. Using six inexpensive
source--summary features, the router predicts how close each verifier comes to the best available verifier for that pair and combines it with measured serving cost.
In pooled evaluations spanning four factuality corpora and two evaluation protocols, \ours{} achieves
a non-dominated quality--latency operating point against all evaluated fixed
verifiers. On the official test split, it reaches $0.8226$ AUROC at $106$ ms per
summary; no fixed baseline is both more accurate and faster. Ablations
show that instance-specific routing, learning how close each verifier comes to the best verifier for each input, and cost-aware selection are central to the improvement. These results show that pre-call routing can improve the
quality--latency trade-off of factuality evaluation while requiring
exactly one verifier call per summary.
Our code is available at
\url{https://anonymous.4open.science/r/efficienteval/}.
\end{abstract}

\section{Introduction}
\label{sec:introduction}

Benchmark evaluation and data filtering check large collections of
generated summaries against their sources. Each summary requires a separate
verifier call, so per-summary latency determines how long such a job takes.

Factuality evaluation is increasingly important for summarization and other
grounded generation tasks \cite{zhong-litman-2025-tale, ye-etal-2026-teaching, wang2026decouplinggenerationselectionbudgetconstrained}.
We study summarization because verification cost grows with source
length: summary sentences are checked against long documents sentence by
sentence or chunk by chunk \cite{laban-etal-2022-summac,zha-etal-2023-alignscore},
unlike the short answers of question answering, sentence-aligned translation, or the short grounding texts of
dialogue and fact verification \cite{honovich-etal-2022-true-evaluating}, and metrics lose reliability on long
documents \cite{zhong-litman-2025-tale,mujahid-etal-2026-stress}.
Several corpora also provide human factuality annotations
\cite{pagnoni-etal-2021-understanding,lee-etal-2024-unisumeval}.
A wide range of automatic verifiers has been
developed, including NLI-based metrics, QA-based evaluators, alignment
models, compact fact checkers, and LLM-based judges
\cite{kryscinski-etal-2020-evaluating,wang-etal-2020-asking,
fabbri-etal-2022-qafacteval,zha-etal-2023-alignscore,
tang-etal-2024-minicheck}. These systems differ substantially not only in
predictive quality, but also in computational cost and failure modes. Recent
analyses further show that factuality metrics can disagree substantially and
that their reliability varies across domains and input conditions
\cite{godbole-jia-2025-verify,mujahid-etal-2026-stress}. Consequently,
committing to one verifier globally can be inefficient: a lightweight
verifier may be sufficient for some source--summary pairs, while others may
benefit from a stronger and more expensive model.

Existing efficiency strategies do not fully address this setting. Methods
such as early exiting, model cascading, and confidence-based escalation reduce
computation by deciding whether additional processing is necessary
\cite{xin-etal-2020-deebert,varshney-baral-2022-model,
wan-etal-2025-fastfact}. More general LLM-routing approaches instead select
among models with different performance--cost profiles
\cite{ding2024hybrid,ong2025routellm,li-etal-2026-llmrouterbench}.
However, conventional cascades typically execute at least one model before
deciding whether to escalate. For factuality evaluation, this means that part
of the verification cost has already been paid before the routing decision is
made. We consider a stricter question: \emph{can we decide which factuality
verifier is worth calling before any verifier is executed?}
This distinction is important for efficiency: unlike cascades, pre-call
routing can avoid unnecessary verifier execution entirely rather than
reducing cost only after part of the verification budget has already
been spent.

We introduce \ours{}, a cost-aware framework for \emph{pre-call factuality
verifier routing}. Given a source document and candidate summary, the router computes six inexpensive source--summary features and predicts how close each candidate verifier comes to the best available verifier for that pair, which we call its relative quality. These predictions are discounted by measured serving cost, after which exactly one verifier is selected and executed. To train the router, we calibrate heterogeneous verifier scores to a common probability scale and construct a target based on each verifier's gap from the best verifier on the same pair that preserves the identity of the best verifier while emphasizing differences among candidate actions. A second calibration stage corrects scores that come from verifiers selected for different inputs. Importantly, no verifier
output, corpus identifier, or gold label is available when the routing
decision is made.

We evaluate \ours{} across four factuality corpora and a broad set of
factuality-verifier configurations under both repeated grouped evaluation and an official-split evaluation
protocol. On evaluation sets that combine several corpora,
\ours{} achieves a non-dominated quality--latency operating point against all
evaluated fixed verifiers. Under the official-split protocol, it reaches
approximately $0.8226$ AUROC at $106$\,ms per summary; no fixed baseline is
both more accurate and faster. Routing ablations show that preserving verifier
call proportions while randomizing instance assignments causes a large
performance drop, while oracle assignment reveals substantial complementarity
within the verifier pool. Multi-call alternatives can recover small additional
quality, but require extra verifier invocations.

Our experiments also identify an important scope condition. The advantage of
routing is strongest on evaluation sets that combine several corpora. When training and testing
are restricted to a single corpus, a fixed verifier selected for that corpus
is generally stronger, and zero-shot transfer to unseen corpora can be weak.
Target-domain data can partially recover this loss, and the magnitude of the
pooled advantage changes with the corpus mixture. We therefore view adaptive
verifier routing as a deployment strategy whose value depends on whether evaluation sets combine several corpora.

Our main contributions are:
\begin{itemize}
    \item We formulate factuality evaluation as \emph{pre-call,
    single-verifier routing}, in which the verifier is selected before any
    verifier output is observed.
    \item We introduce training the router to predict how close each verifier comes to the best verifier on each input and a cost-aware selection rule that jointly model verifier suitability and measured serving cost.
    \item We show that pre-call routing yields a non-dominated
    quality--latency operating point against a broad set of fixed verifiers,
    while requiring exactly one verifier call per summary.
    \item We characterize the scope of verifier routing through single-corpus,
    cross-corpus adaptation, corpus-mixture, and multi-call analyses.
\end{itemize}

\section{Related Work}
\label{sec:related}

\subsection{Automatic Factuality Evaluation}

Factuality evaluation for summarization has been studied through NLI-, QA-,
alignment-, and classifier-based approaches, including FactCC
\cite{kryscinski-etal-2020-evaluating}, QAGS
\cite{wang-etal-2020-asking}, SummaC
\cite{laban-etal-2022-summac}, QAFactEval
\cite{fabbri-etal-2022-qafacteval}, FactKB
\cite{feng-etal-2023-factkb}, WeCheck
\cite{wu-etal-2023-wecheck}, AlignScore
\cite{zha-etal-2023-alignscore}, MiniCheck
\cite{tang-etal-2024-minicheck}, and FactCG
\cite{lei-etal-2025-factcg}. Recent systems extend verification to modern
LLM and RAG settings, including HHEM \cite{hhem-2.1-open},
LettuceDetect \cite{kovács2025lettucedetecthallucinationdetectionframework},
and Granite Guardian \cite{padhi2024graniteguardian}.

Recent benchmarks and analyses further show that verifier reliability varies
substantially across domains and error types
\cite{bao-etal-2025-faithbench,godbole-jia-2025-verify,
mujahid-etal-2026-stress}. Rather than proposing another fixed metric, our
work exploits these differences among verifiers by selecting among existing factuality
verifiers on a per-instance basis.

\subsection{Efficient Factuality Evaluation}

Prior work improves inference efficiency through early exiting, adaptive
computation, speculative decoding, and model cascading
\cite{xin-etal-2020-deebert,schuster2022confident,
leviathan2023fast,varshney-baral-2022-model}. In factuality evaluation,
FaStFact reduces verification cost through confidence-based pre-verification
\cite{wan-etal-2025-fastfact}, while E-Verify uses lightweight
embedding-based verification \cite{liu-etal-2025-e}.

These methods primarily make a verifier or verification pipeline cheaper.
EfficientEval instead asks which verifier should be called before any verifier
runs, and commits to exactly one verifier.

\subsection{Routing, Cascading, and Selective Computation}

Cost-aware routing has been studied for heterogeneous language models in
FrugalGPT \cite{chen2023frugalgptuselargelanguage}, AutoMix \cite{aggarwal2024automix}, Hybrid LLM \cite{ding2024hybrid}, and RouteLLM \cite{ong2025routellm}. Recent work further studies calibrated
delegation and performance--cost routing
\cite{pona2026calibratethendelegatesafetymonitoringrisk,
li-etal-2026-llmrouterbench}. HalluScan also considers Adaptive Detection Routing (ADR), which predicts a
single hallucination-risk score and maps inputs to ordered detector tiers \cite{cherif2026halluscansystematicbenchmarkdetecting}.
We include a task-adapted implementation of ADR
as a direct one-call routing baseline in our experiments. EfficientEval
differs by predicting verifier-specific relative quality rather than a single
input-risk score, while explicitly incorporating measured verifier cost into
selection.

We also adapt four pre-call routing methods to factuality
verification: IRT-Router \cite{song-etal-2025-irt}, MixLLM
\cite{wang-etal-2025-mixllm}, Query Routing for Homogeneous Tools
\cite{mu-etal-2024-query}, and Zooter \cite{lu-etal-2024-routing}
(Appendix~\ref{sec:adapted-precall-baselines}). Our cascade baselines
represent post-call escalation as in model cascading
\cite{varshney-baral-2022-model}, FrugalGPT, and AutoMix; Hybrid LLM and
RouteLLM are discussed without experimental baselines.

\section{EfficientEval}
\label{sec:method}

\begin{figure*}[t]
\centering
\includegraphics[width=\textwidth]{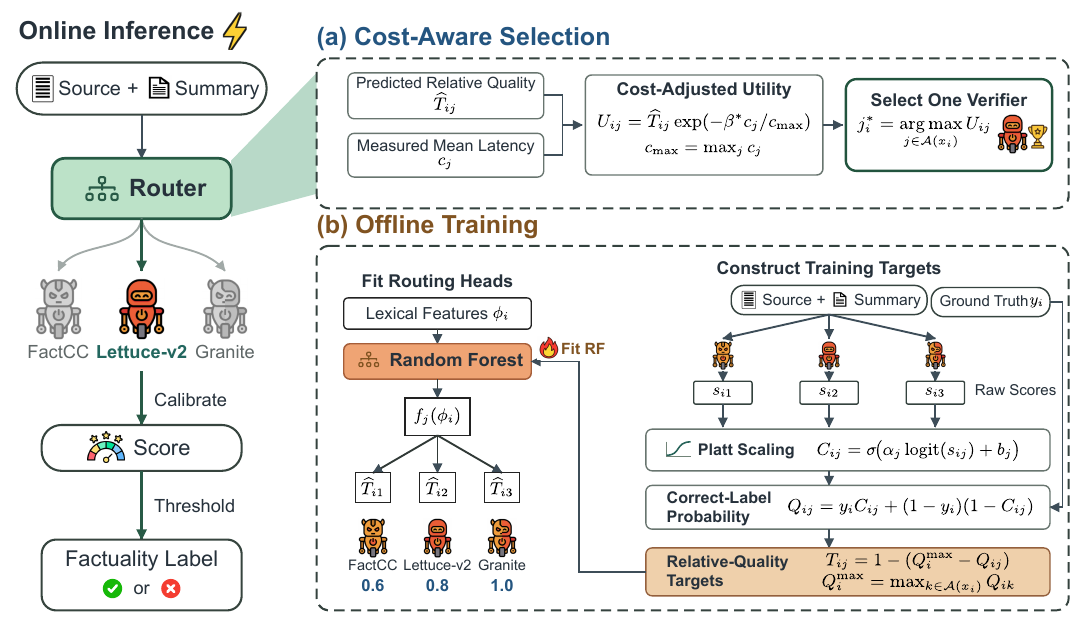}
\caption{\ours{} routes each source--summary pair before running a verifier. \textbf{Left, online inference.} The router selects and runs one verifier, then calibrates its score and thresholds it to produce a factuality label. \textbf{(a) Cost-aware selection.} The router uses lexical features to predict each verifier's relative quality, discounts the predictions by measured latency, and selects the verifier with the highest utility. \textbf{(b) Offline training.} All verifiers score labeled pairs. Per-verifier Platt scaling and ground-truth labels yield correct-label probabilities, which are converted to relative-quality targets using the best verifier on each pair. These targets supervise the random forest routing heads.}
\label{fig:method}
\end{figure*}

\subsection{Pre-Call Verifier Routing}
\label{sec:routing}

Let $x_i=(D_i,S_i)$ denote a source document and candidate summary with
factuality label $y_i\in\{0,1\}$. Given a pool of pretrained factuality
verifiers $\mathcal{M}=\{m_1,\ldots,m_k\}$, our goal is to select one verifier
for each instance rather than applying a single verifier globally.

The defining constraint is that routing occurs \emph{before} any verifier is
executed. The routing policy therefore observes only inexpensive features
$\phi(x_i)$ computed directly from $(D_i,S_i)$ and cannot use verifier scores,
gold labels, corpus identity, or dataset metadata. After routing, exactly one
verifier is executed.

As illustrated in Figure~\ref{fig:method}, \ours{} uses six inexpensive
source--summary features: structured-line ratio, BM25 top-3 mean, entity
coverage, entity--value colocation, year count, and conflicting-value rate.
These features characterize source structure and evidence support rather than
serve as a standalone factuality metric.
Each feature describes an input property that affects which verifier
is reliable, and all six are computed before any verifier runs. The structured-line ratio identifies sources organized as
headings, lists, tables, or field--value records rather than running prose.
BM25 top-3 mean and entity coverage measure how closely the summary's wording
and entities follow the source. Entity--value colocation, year count, and
conflicting-value rate describe numerical claims and whether the retrieved
source evidence supports them. A feature ablation (Table~\ref{tab:abl-feat}) and a learned-embedding
comparison (Appendix~\ref{sec:learned-routing-representations}) support this choice. Feature definitions and additional
implementation details are given in Appendix~\ref{sec:features}.

Our deployed routing pool contains three  verifiers:
FactCC, Lettuce-v2, and Granite-Guardian-3.1-2B. They differ substantially in
predictive behavior and serving cost, providing the differences needed for
instance-dependent selection.

\subsection{\texorpdfstring{Relative-Quality Target}{Relative-Quality Target}}
\label{sec:relative-quality}

Verifier scores are not directly comparable across systems. We first map the
raw score $s_{ij}$ of verifier $j$ to a calibrated support probability using
per-verifier Platt scaling,
\begin{equation}
C_{ij}
=
\sigma\!\left(
\alpha_j\operatorname{logit}(s_{ij})+b_j
\right).
\label{eq:platt}
\end{equation}

We then measure how much probability verifier $j$ assigns to the correct label:
\begin{equation}
Q_{ij}
=
y_i C_{ij} + (1-y_i)(1-C_{ij}).
\label{eq:true-quality}
\end{equation}

Absolute quality $Q_{ij}$ mixes verifier suitability with instance difficulty. For routing, we instead train the router to predict how close each verifier comes to the strongest available verifier. Let
\begin{equation}
Q_i^{\max}
=
\max_{k\in\mathcal{A}(x_i)} Q_{ik},
\end{equation}
where $\mathcal{A}(x_i)$ is the set of verifiers available for instance $i$.
We define the relative-quality target as
\begin{equation}
T_{ij}
=
1-\left(Q_i^{\max}-Q_{ij}\right).
\label{eq:relative-quality}
\end{equation}

The best verifier receives target value $1$, while other actions are penalized according to their quality gap from the best. This transformation preserves the preferred action because
$\arg\max_j T_{ij}=\arg\max_j Q_{ij}$.

For each verifier $j$, we train an independent Random Forest regressor
$f_j(\phi_i)$ to predict $\widehat{T}_{ij}$. Thus, the router estimates each
verifier's suitability using only information available before verifier
inference.

\subsection{Cost-Aware Selection}
\label{sec:selection}

Routing solely by predicted quality can overuse expensive verifiers. We
therefore combine predicted relative quality with measured serving cost.
Let $c_j$ be the mean latency of verifier $j$ measured on the fit partition,
and let $c_{\max}=\max_j c_j$. We define
\begin{equation}
U_{ij}
=
\widehat{T}_{ij}
\exp\!\left(
-\beta\frac{c_j}{c_{\max}}
\right),
\label{eq:utility}
\end{equation}
and select
\begin{equation}
j_i^*
=
\arg\max_{j\in\mathcal{A}(x_i)} U_{ij}.
\label{eq:route}
\end{equation}

The parameter $\beta\geq0$ controls the quality--cost trade-off: $\beta=0$
uses predicted quality alone, whereas larger values increasingly favor cheaper
verifiers. We select $\beta$ on validation data as the least expensive
operating point whose AUROC remains within tolerance $\epsilon$ of the best
validation AUROC. The exact selection rule and candidate grid are given in
Appendix~\ref{sec:cost-details}.

\subsection{Calibration and Inference}
\label{sec:calibration}

Because routing changes which verifier outputs are observed, the routed scores come from different verifiers for different inputs and may need recalibration even after per-verifier calibration. We therefore fit a non-decreasing isotonic calibration map $g$ on validation outputs:
\begin{equation}
p_i
=
g\!\left(C_{i,j_i^*}\right).
\label{eq:isotonic}
\end{equation}

All fitted objects---per-verifier calibration, routing heads, verifier costs,
the cost parameter, final calibration, and verifier action space---are
selected using only training and validation data. At inference time,
\ours{} computes the cheap features, predicts relative quality, selects
$j_i^*$ using Equation~\ref{eq:route}, and executes only that verifier. Thus, no verifier output is observed before routing and
exactly one verifier call is made per summary. Additional calibration and
training details are provided in
Appendices~\ref{sec:calibration-details} and~\ref{sec:training-details}.

\section{Results}
\label{sec:results}

\subsection{Main Quality--Cost Results}
\label{sec:main-results}

\paragraph{Evaluation setup.}
We evaluate on CoGenSumm \cite{falke-etal-2019-ranking}, FRANK \cite{pagnoni-etal-2021-understanding}, RAGTruth \cite{niu-etal-2024-ragtruth}, and UniSumEval \cite{lee-etal-2024-unisumeval} under two
complementary protocols. Protocol~A uses repeated source-grouped evaluation
over the pooled collection, whereas Protocol~B preserves the official
training and official-split test splits. Results are averaged over ten seeds.
AUROC and end-to-end latency are our primary quality--cost measures \cite{huang2005using, mcdermott2024closer, collot-etal-2026-balanced, zitzler1999multiobjective}.
We report mean end-to-end latency per summary at batch size one on a
single NVIDIA GB10 GPU. Appendix~\ref{sec:evaluation-protocols} describes the
timing procedure, and Appendix~\ref{sec:verifier-runtime} reports the component
breakdown.
Full dataset, protocol, and implementation details are given in
Appendix~\ref{sec:setup}.

\begin{figure}[t]
\centering
\includegraphics[width=\columnwidth]{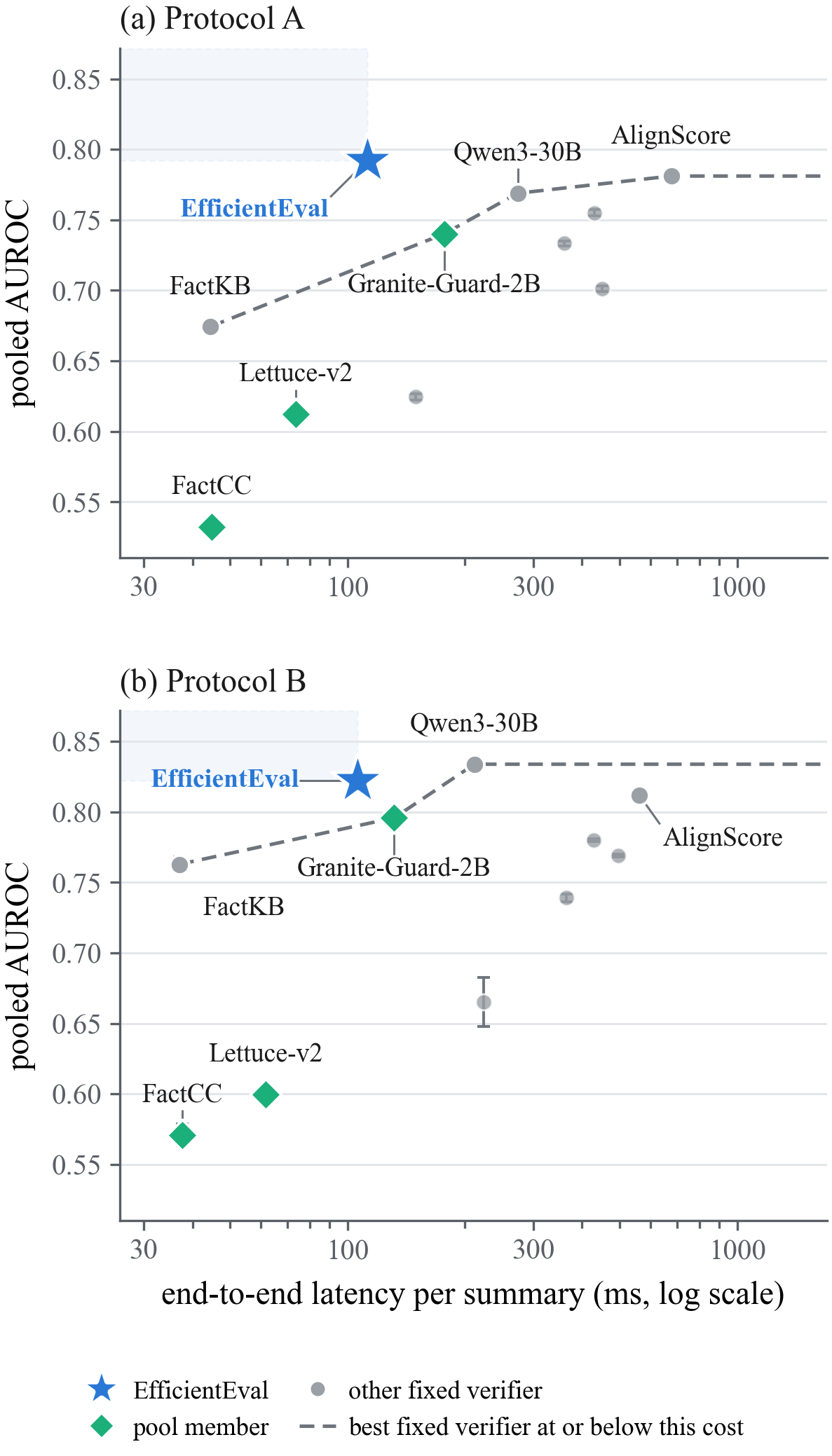}
\caption{\textbf{No fixed verifier is both cheaper and more accurate than \ours{} under either
protocol}: the shaded region is empty. Each fixed-verifier point is one row of Table~\ref{tab:main}; error bars
are $\pm1$ standard deviation over ten seeds. The dashed line joins the fixed verifiers that no
cheaper fixed verifier beats; under Protocol~B it rises above \ours{} at Qwen3-30B, which costs
$211.6$\,ms against our $106.1$.}
\label{fig:pareto}
\end{figure}

\begin{table*}[t]
\centering
\scriptsize
\setlength{\tabcolsep}{3pt}
\renewcommand{\arraystretch}{1.05}
\caption{Quality--cost comparison of \ours{} with ten fixed verifiers and five pre-call routing baselines under
Protocols~A and~B. Results are averaged over ten seeds. Higher values are
better except for latency (ms); the best value in each column is shown in
bold. Statistical comparisons are reported in
Appendix~\ref{sec:statistical-testing}. Tests for the four additional routers are in Appendix~\ref{sec:adapted-precall-baselines}. \ours{} results use cached-score replay with measured verifier latency;
live end-to-end re-execution is reported in
Appendix~\ref{sec:live-execution}.}
\label{tab:main}
\resizebox{\textwidth}{!}{%
\begin{tabular}{@{}lrrrrrrrrrrrr@{}}
\toprule
& \multicolumn{6}{c}{Protocol~A}
& \multicolumn{6}{c}{Protocol~B} \\
\cmidrule(lr){2-7}
\cmidrule(lr){8-13}
System
& AUROC & AUPRC & BAcc & F1 & ms & HV
& AUROC & AUPRC & BAcc & F1 & ms & HV \\
\midrule

EfficientEval
& \textbf{0.7933} & \textbf{0.7838}
& \textbf{0.7195} & 0.6586
& 112.5 & \textbf{0.5206}
& 0.8226 & 0.8352 & 0.7415 & 0.7089
& 106.1 & \textbf{0.5766} \\

\multicolumn{13}{@{}l}{\textit{Pre-call routing baselines}} \\

ADR-v1 (HalluScan-style) \cite{cherif2026halluscansystematicbenchmarkdetecting}
& 0.7674 & 0.6925 & 0.7089 & 0.6423 & 129.0 & 0.4658
& 0.7968 & 0.8040 & 0.7342 & 0.7080 & 124.9 & 0.5196 \\

IRT-Router \cite{song-etal-2025-irt} & 0.7432 & 0.6782 & 0.7060 & \textbf{0.6646} & 110.8 & 0.4325
& 0.7537 & 0.7248 & 0.7063 & 0.7126 & 86.4 & 0.4635 \\

MixLLM \cite{wang-etal-2025-mixllm} & 0.7715 & 0.7623 & 0.6989 & 0.6123 & 121.7 & 0.4769
& 0.8004 & 0.8179 & 0.7276 & 0.6679 & 120.6 & 0.5283 \\

Query Routing \cite{mu-etal-2024-query} & 0.7725 & 0.7624 & 0.6973 & 0.6181 & 119.0 & 0.4802
& 0.7886 & 0.8065 & 0.7010 & 0.6637 & 102.3 & 0.5182 \\

Zooter \cite{lu-etal-2024-routing} & 0.7836 & 0.7730 & 0.7024 & 0.6198 & 116.3 & 0.5013
& 0.8128 & 0.8250 & 0.7381 & 0.6985 & 108.2 & 0.5579 \\

\multicolumn{13}{@{}l}{%
\textit{Fixed verifiers in the EfficientEval routing pool}
} \\

Granite-Guardian-3.1-2B \cite{padhi2024graniteguardian}
& 0.7402 & 0.7290 & 0.6723 & 0.5597
& 177.3 & 0.3953
& 0.7958 & 0.8194 & 0.7287 & 0.6772
& 131.8 & 0.5137 \\

Lettuce-v2 \cite{kovács2025lettucedetecthallucinationdetectionframework}
& 0.6122 & 0.5575 & 0.6123 & 0.4359
& 73.7 & 0.2078
& 0.5995 & 0.5949 & 0.5999 & 0.4192
& 61.6 & 0.1868 \\

FactCC \cite{kryscinski-etal-2020-evaluating}
& 0.5324 & 0.4533 & 0.5161 & 0.4774
& 44.9 & 0.0618
& 0.5709 & 0.5686 & 0.5339 & 0.4534
& 37.6 & 0.1365 \\

\multicolumn{13}{@{}l}{%
\textit{Fixed verifiers outside the routing pool}
} \\

Qwen3-30B \cite{yang2025qwen3technicalreport}
& 0.7689 & 0.7766 & 0.7186 & 0.6331
& 273.3 & 0.3908
& \textbf{0.8338} & \textbf{0.8530}
& \textbf{0.7725} & \textbf{0.7410}
& 211.6 & 0.5264 \\

AlignScore \cite{zha-etal-2023-alignscore}
& 0.7811 & 0.7652 & 0.6845 & 0.5930
& 677.3 & 0.1814
& 0.8117 & 0.8380 & 0.7306 & 0.7301
& 561.7 & 0.2732 \\

FactCG \cite{lei-etal-2025-factcg}
& 0.7550 & 0.7587 & 0.6985 & 0.6023
& 429.9 & 0.2907
& 0.7800 & 0.8229 & 0.7370 & 0.6788
& 427.5 & 0.3206 \\

WeCheck \cite{wu-etal-2023-wecheck}
& 0.7334 & 0.7234 & 0.6603 & 0.5287
& 359.3 & 0.2990
& 0.7691 & 0.8086 & 0.7030 & 0.6233
& 496.0 & 0.2713 \\

FactKB \cite{feng-etal-2023-factkb}
& 0.6743 & 0.6903 & 0.6527 & 0.4822
& \textbf{44.5} & 0.3331
& 0.7628 & 0.8026 & 0.7173 & 0.6121
& \textbf{37.0} & 0.5062 \\

MiniCheck-FT5 \cite{tang-etal-2024-minicheck}
& 0.7012 & 0.6624 & 0.6572 & 0.5597
& 451.0 & 0.2209
& 0.7391 & 0.7622 & 0.6963 & 0.6322
& 364.0 & 0.3041 \\

HHEM \cite{hhem-2.1-open}
& 0.6245 & 0.6084 & 0.5840 & 0.3381
& 149.6 & 0.2118
& 0.6652 & 0.6903 & 0.6190 & 0.3875
& 223.3 & 0.2566 \\

\bottomrule
\end{tabular}%
}
\end{table*}

Table~\ref{tab:main} and Figure~\ref{fig:pareto} summarize the main
quality--cost comparison. Under Protocol~A, \ours{} achieves the highest
AUROC among the systems in Table~\ref{tab:main}, reaching $0.7933$ at $112.5$\,ms.
Under the official-split Protocol~B, Qwen3-30B attains a slightly higher AUROC
($0.8338$ vs.\ $0.8226$), but requires approximately twice the latency
($211.6$ vs.\ $106.1$\,ms).
At matched or higher AUROC, the routed operating points reduce latency
by 81.1\% relative to AlignScore, 75.2\% relative to FactCG, and
78.6\% relative to WeCheck under Protocol~B; Qwen3-30B's higher AUROC
is not reached by the evaluated cost grid.

Across both protocols, \ours{} occupies a non-dominated quality--latency
operating point relative to the evaluated fixed verifiers and strictly
dominates ADR-v1, a matched pre-call single-verifier routing baseline.
Relative to ADR-v1, \ours{} improves AUROC by 0.0259 while reducing
latency by 12.7\% under Protocol~A, and improves AUROC by 0.0257 while
reducing latency by 15.0\% under Protocol~B. The resulting operating point is therefore
non-dominated: stronger fixed alternatives require substantially greater
latency, whereas cheaper alternatives sacrifice more predictive quality.
\ours{} also achieves the highest HV among the systems in
Table~\ref{tab:main} under both protocols. Full auxiliary
metrics are reported in Table~\ref{tab:main}.
Paired source-document bootstrap comparisons further show significant AUROC
differences in favor of \ours{} against nine of ten fixed verifiers under
Protocol~A and eight of ten under Protocol~B; full confidence intervals and
multiple-comparison-adjusted results are reported in
Appendix~\ref{sec:statistical-testing}.

EfficientEval achieved higher AUROC than all four adapted
routers under both protocols after Bonferroni correction.
Under Protocol~B, Zooter was closest in AUROC, reaching $0.8128$
at $108.2$\,ms compared with $0.8226$ at $106.1$\,ms for EfficientEval.
Query Routing and IRT-Router used less time per summary and achieved lower
AUROC (Appendix~\ref{sec:adapted-precall-baselines}).

\subsection{What Drives the Gain?}
\label{sec:key-ablation}

\begin{table}[t]
\centering
\small
\setlength{\tabcolsep}{2pt}
\renewcommand{\arraystretch}{1.03}
\caption{Key ablations under the official-split Protocol~B.
Complete results under both protocols are reported in
Appendices~\ref{sec:ablations} and~\ref{sec:routing-baselines}.}
\label{tab:key-ablation}
\begin{tabular}{@{}lrrr@{}}
\toprule
Variant & AUROC & ms & Calls \\
\midrule
\ours{} & 0.8226 & 106.1 & 1.00 \\
No cost term ($\beta=0$) & 0.8090 & 142.7 & 1.00 \\
Random routing (matched call shares) & 0.6607 & 102.9 & 1.00 \\
Oracle routing & 0.9914 & 117.5 & 1.00 \\
Absolute-quality target & 0.8143 & 111.0 & 1.00 \\
Is-best target & 0.7879 & 130.1 & 1.00 \\
Learned-deferral cascade & 0.7767 & 161.8 & 1.78 \\
Second call (small margin) & 0.8285 & 125.9 & 1.16 \\
\bottomrule
\end{tabular}
\end{table}

Table~\ref{tab:key-ablation} isolates the main design choices.
Destroying instance-specific assignment while preserving approximately the
same verifier-use profile reduces Protocol~B AUROC from $0.8226$ to
$0.6607$, whereas oracle assignment reaches $0.9914$, indicating substantial
complementarity within the verifier pool. Removing the cost term also lowers
AUROC while increasing latency, showing that cost-aware selection affects both
which verifier is chosen and the resulting operating point.

Targets that distinguish degrees of verifier quality is preferable to binary routing targets under the official-split protocol: the absolute-quality target reaches $0.8143$ AUROC and a binary target that marks the best verifier $0.7879$, compared with $0.8226$ for the relative-quality target.
Post-call computation offers a different trade-off: the strongest second-call
variant raises AUROC modestly to $0.8285$, but increases latency to
$125.9$\,ms and requires $1.16$ verifier calls per summary. Full pool,
feature, calibration, target, and cascade ablations are reported in
Appendices~\ref{sec:ablations} and~\ref{sec:routing-baselines}.

Additional ablations show that Granite-Guardian contributes most strongly
within the routing pool, while the structured-line and BM25 features have the
largest individual feature effects (Appendix~\ref{sec:ablations}, \ref{sec:learned-routing-representations}).

\section{Scope and Generalization}
\label{sec:scope}

\begin{table*}[t]
\centering\small
\setlength{\tabcolsep}{3.5pt}
\caption{Pooled and per-corpus AUROC under Protocol~B for systems trained on all four
corpora, averaged over ten seeds. Macro is the unweighted mean of the four per-corpus values.
Same and Cross restrict pooled AUROC to positive--negative pairs from the same corpus (20.2\% of
pairs) or from different corpora. The shuffled row
permutes \ours{}'s routing decisions within each corpus, preserving each corpus's call shares.
Appendix~\ref{sec:pooled-within-corpus} reports all systems.}
\label{tab:pooled-split}
\begin{tabular}{@{}lrrrrrrrrr@{}}
\toprule
& & \multicolumn{4}{c}{Per corpus} & & \multicolumn{2}{c}{Pair type} & \\
\cmidrule(lr){3-6}\cmidrule(lr){8-9}
System & Pooled & CoGenSumm & FRANK & RAGTruth & UniSumEval & Macro & Same & Cross & ms \\
\midrule
\ours{} & 0.823 & 0.685 & 0.825 & 0.638 & 0.591 & 0.685 & 0.758 & 0.839 & 106.1 \\
\quad shuffled within corpus & 0.767 & 0.648 & 0.784 & 0.637 & 0.557 & 0.657 & 0.728 & 0.777 & 109.3 \\
Granite-3.1-2B & 0.796 & 0.793 & 0.844 & 0.622 & 0.669 & 0.732 & 0.775 & 0.801 & 131.8 \\
Qwen3-30B & 0.834 & 0.755 & 0.827 & 0.660 & 0.698 & 0.735 & 0.773 & 0.849 & 211.6 \\
FactCG & 0.780 & 0.815 & 0.842 & 0.778 & 0.637 & 0.768 & 0.814 & 0.771 & 427.5 \\
Cheap features only & 0.797 & 0.546 & 0.725 & 0.616 & 0.480 & 0.592 & 0.676 & 0.827 & 27.3 \\
\bottomrule
\end{tabular}
\end{table*}
\begin{table*}[t]
\centering\small
\caption{\ours{} and a fixed verifier selected from 15 candidates with the same label budget under Protocol~B. Each cell reports mean AUROC / latency in milliseconds. The target-only and mixed workloads use separate fixed-verifier selections. Appendix~\ref{sec:cross-corpus-results} gives the selection rules, and Table~\ref{tab:w1-labels-full} gives all ten budgets.}
\label{tab:w1-labels}
\begin{tabular}{@{}llr rr rr@{}}
\toprule
&&& \multicolumn{2}{c}{Target corpus only} & \multicolumn{2}{c}{Four-corpus mixture} \\
\cmidrule(lr){4-5}\cmidrule(l){6-7}
Target corpus & Share & $k$ & \ours{} & Fixed & \ours{} & Fixed \\
\midrule
CoGenSumm & 0\% & 0 & 0.652 / 50 & 0.769 / 535 & 0.817 / 88 & 0.815 / 562 \\
 & 10\% & 54 & 0.645 / 41 & 0.769 / 394 & 0.819 / 83 & 0.815 / 562 \\
 & 30\% & 160 & 0.684 / 45 & 0.764 / 497 & 0.823 / 87 & 0.815 / 562 \\
 & 100\% & 535 & 0.680 / 43 & 0.782 / 551 & 0.822 / 86 & 0.815 / 562 \\
\addlinespace[2pt]
FRANK & 0\% & 0 & 0.833 / 142 & 0.846 / 149 & 0.802 / 119 & 0.782 / 428 \\
 & 10\% & 67 & 0.791 / 123 & 0.836 / 158 & 0.779 / 108 & 0.782 / 428 \\
 & 30\% & 201 & 0.819 / 107 & 0.884 / 21 & 0.805 / 97 & 0.782 / 428 \\
 & 100\% & 669 & 0.825 / 90 & 0.884 / 21 & 0.823 / 86 & 0.815 / 562 \\
\addlinespace[2pt]
UniSumEval & 0\% & 0 & 0.537 / 229 & 0.620 / 1873 & 0.754 / 92 & 0.815 / 562 \\
 & 10\% & 109 & 0.565 / 206 & 0.661 / 852 & 0.779 / 91 & 0.815 / 562 \\
 & 30\% & 327 & 0.566 / 203 & 0.685 / 855 & 0.801 / 81 & 0.815 / 562 \\
 & 100\% & 1,089 & 0.592 / 201 & 0.656 / 1987 & 0.822 / 87 & 0.815 / 562 \\
\addlinespace[2pt]
RAGTruth & 0\% & 0 & 0.543 / 84 & 0.664 / 183 & 0.767 / 106 & 0.834 / 212 \\
 & 10\% & 298 & 0.613 / 101 & 0.790 / 514 & 0.798 / 111 & 0.817 / 527 \\
 & 30\% & 895 & 0.640 / 63 & 0.789 / 275 & 0.810 / 90 & 0.815 / 562 \\
 & 100\% & 2,983 & 0.638 / 52 & 0.787 / 234 & 0.823 / 87 & 0.815 / 562 \\
\bottomrule
\end{tabular}
\end{table*}
\subsection{Single-Corpus Evaluation}
\label{sec:single-corpus}

When training and evaluation are restricted to a single corpus, routing is
not consistently advantageous. Under Protocol~B, the validation-selected
\emph{unexposed} fixed verifier exceeds \ours{} on CoGenSumm
($0.7690$ vs.\ $0.6898$), FRANK ($0.8267$ vs.\ $0.8150$), and
UniSumEval ($0.6642$ vs.\ $0.6380$), and matches it on RAGTruth
($0.6214$). This contrasts with the pooled setting and suggests that routing is most useful when evaluation sets combine several corpora. Complete
per-corpus results are reported in Appendix~\ref{sec:single-corpus-results}.

A complementary decomposition of the pooled-trained Protocol~B system leads
to the same conclusion. Without any corpus-specific retraining,
EfficientEval obtains $0.6847$ macro-average within-corpus AUROC, compared
with $0.7320$ for Granite-Guardian-3.1-2B and $0.7350$ for Qwen3-30B,
despite its strong pooled AUROC of $0.8226$.
This difference arises because pooled AUROC also contains cross-corpus
positive--negative comparisons.
Only 20.2\% of positive--negative pairs come from the same corpus (Table~\ref{tab:pooled-split}). On these pairs, \ours{} reaches $0.758$ AUROC, compared with
$0.775$ for Granite-Guardian-3.1-2B; on cross-corpus pairs it reaches $0.839$,
compared with $0.801$. Its pooled gain over this verifier therefore comes from
cross-corpus pairs. Routing decisions within a corpus still contribute:
permuting them within each corpus lowers pooled AUROC from $0.8226$ to $0.7667$ ($p=0.002$, permutation
test). The pooled result thus characterizes evaluation sets that combine
several corpora.
Appendix~\ref{sec:pooled-within-corpus}
provides the full decomposition.

\subsection{Cross-Corpus Transfer and Adaptation}
\label{sec:cross-corpus}


Zero-shot performance varies sharply: \ours{} reaches $0.8333$ AUROC on
FRANK and $0.6516$ on CoGenSumm, but only $0.5430$ on RAGTruth and
$0.5369$ on UniSumEval.

Target-domain supervision affects quality and cost differently across corpora.
RAGTruth improves substantially in both dimensions, rising to $0.6380$ AUROC
while latency falls from $83.8$ to $52.0$\,ms.
With 597 labeled target examples (20\%), it already reaches $0.6334$.
UniSumEval improves more
gradually, reaching $0.5923$ AUROC while latency decreases from $228.9$ to
$201.2$\,ms. FRANK shows a different pattern: AUROC remains near its strong
zero-shot level, while latency falls from $142.3$ to $89.9$\,ms. Thus,
target-domain data can improve the routing policy not only by increasing
predictive quality, but also by shifting traffic toward cheaper verifier
actions.
The complete adaptation sweep, including the number of labeled target examples at each training fraction, is reported in Table~\ref{tab:fewshot-curve} in Appendix~\ref{sec:cross-corpus-results}.

Table~\ref{tab:w1-labels} compares adapting \ours{} with selecting
a fixed verifier using the same labeled target examples. On the target corpus
alone, the fixed verifier achieved higher mean AUROC at every tested label
budget. On the four-corpus mixture, \ours{} achieved higher mean AUROC and
lower mean latency than the strongest member of its three-verifier pool with
0--597 target labels, depending on the corpus. With all target labels, \ours{} achieved $0.822$--$0.823$ AUROC at 86--87\,ms on the mixture,
compared with $0.815$ at 562\,ms for the fixed verifier.

\subsection{Sensitivity to Corpus Mixture}
\label{sec:mixture-main}

The pooled result also depends on the deployment mixture. Under Protocol~B,
\ours{} reaches $0.8223$ AUROC under the natural test-set proportions and
$0.7578$ under uniform corpus weighting; Qwen3-30B reaches $0.8342$ and
$0.7915$, respectively. Thus, the magnitude of the routing advantage changes with corpus composition, reinforcing the conclusion that routing is most useful on evaluation sets that combine several corpora. Complete mixture-weighted results are
reported in Appendix~\ref{sec:mixture-sensitivity}.

\section{Discussion}
\label{sec:discussion}

Our results show that factuality evaluation can benefit from instance-dependent
verifier selection. On evaluation sets that combine several corpora, \ours{} achieves a
non-dominated quality--latency operating point: no evaluated fixed verifier is
both more accurate and faster. Randomizing verifier assignments while
preserving call proportions causes a large performance drop, whereas oracle
routing reveals substantial remaining headroom, confirming that the benefit
comes from exploiting verifier complementarity.

The cheap routing features also carry useful factuality signal, with
structured-line ratio and BM25 alignment contributing most strongly.
Training the router to predict how close each verifier comes to the best verifier on each input provides a signal for choosing among verifiers, while cost-aware selection converts these predictions into a practical one-call operating point.

The benefit is distribution dependent. Routing is less competitive in
single-corpus settings and transfers unevenly to unseen corpora, while
target-domain data can recover part of this loss. The pooled-trained
decomposition further shows that pooled AUROC should not be interpreted as
uniform within-corpus superiority: EfficientEval reaches $0.8226$ pooled
AUROC but $0.6847$ macro within-corpus AUROC. Much of the pooled ranking therefore reflects rankings between summaries from different corpora, where the router can exploit substantial differences in verifier suitability across input distributions. Overall, pre-call routing is most useful when evaluation sets combine several corpora.

\section{Conclusion}
\label{sec:conclusion}

We introduced \ours{}, a cost-aware framework that selects exactly one
factuality verifier before any verifier is executed. Using inexpensive source--summary features, predictions of how close each verifier comes to the best verifier, and measured serving cost, \ours{} achieves a non-dominated quality--latency operating point on a  pooled benchmark spanning four factuality corpora. The results establish pre-call verifier routing as a promising mechanism for improving factuality-evaluation efficiency, particularly for evaluation sets that mix corpora.

\section{Limitations}
\label{sec:limitations}

Our deployed router uses only three verifiers and six manually designed
features. Larger verifier pools or richer routing representations may provide
better assignments but may also require substantially more training data and
computation. The gap to oracle routing indicates considerable room for
improvement.

Routing performance is also distribution dependent. Single-corpus and
zero-shot cross-corpus results show that a routing policy learned on one
mixture of corpora may not transfer reliably to another, so deployment on new
distributions requires validation or adaptation.

When labeled target examples are unavailable, a fixed verifier
selected using labeled source data provides a fallback, although its
performance on the target corpus remains uncertain. Label-efficient and
zero-shot adaptation remain directions for future work.

Pooled AUROC also mixes within- and cross-corpus ranking pairs. Because the
four corpora differ substantially in label prevalence and input
characteristics, pooled performance can exceed macro-averaged within-corpus
performance. We therefore report a within-corpus decomposition in
Appendix~\ref{sec:pooled-within-corpus} and interpret the main pooled results
as characterizing evaluation sets that combine several corpora rather than uniform per-corpus superiority.

Finally, the cost penalty uses each verifier's mean fit-partition latency
rather than an instance-specific cost prediction, although actual verifier
cost varies with document length and execution structure. Our measurements
are batch-one, warm-cache serving measurements on a fixed hardware and
software stack; batching or a different implementation may change the
relative latency profile. Extending the router to predict instance-specific
serving cost is a natural direction for future work.

\section*{Ethical Considerations}

\ours{} changes which factuality verifier is executed but does not eliminate
the errors or biases of the underlying evaluators. Routed scores should
therefore not be treated as guarantees of factual correctness, particularly
in high-stakes settings. Because stronger cost penalties may favor cheaper
verifiers at the expense of predictive quality, deployments should validate
both factuality performance and resource use on representative data.

Because routing depends on inexpensive surface features, an adversarial input
could potentially be constructed to appear easy to the router and thereby
increase the probability of selection by a weaker verifier. Deployments
exposed to adversarial inputs should therefore validate routing robustness or
restrict the action pool to verifiers that are individually acceptable for
the application.

\bibliography{ref,ref_w4}

\appendix

\section{Full Experimental Setup}
\label{sec:setup}
This section provides the datasets, verifier inventory, evaluation protocols,
baselines, implementation environment, and evaluation measures used throughout
the experiments. Unless stated otherwise, all reported results are averaged
over ten random seeds.
\subsection{Datasets}
We evaluate on CoGenSumm, FRANK, RAGTruth, and UniSumEval and map their
corpus-specific annotations to a common summary-level binary target,
where $y=1$ denotes a fully supported summary. CoGenSumm provides an
official summary-level verdict, which we map as \texttt{Correct}$\to1$
and \texttt{Incorrect}$\to0$. The remaining corpora provide finer-grained
annotations, which we aggregate by strict conjunction: a summary is positive
only if every annotated unit is supported. For FRANK, a sentence is supported
only when all annotators mark no factual error; for UniSumEval, a sentence is
supported when its error-type set is \texttt{NoE}; and for RAGTruth, a
response is supported when it contains no annotated hallucination span.
Source-document identity is defined from the normalized source text, and all
candidate summaries associated with one source are kept in the same group.

Table~\ref{tab:data} summarizes the official training and test
splits. The four corpora differ substantially in both size and label
distribution. In particular, CoGenSumm exhibits a large train--test shift in
the supported-class rate ($0.493$ to $0.780$), while FRANK is strongly
skewed toward unsupported summaries in both splits. These differences
motivate evaluation with threshold-independent ranking measures in addition
to thresholded classification metrics.

\begin{table}[t]
\centering
\scriptsize
\setlength{\tabcolsep}{2.5pt}
\renewcommand{\arraystretch}{1.05}
\caption{Dataset statistics by split. Sources and summaries denote the
numbers of source documents and candidate summaries, respectively.
Supported rate is the proportion of positive factuality labels, and
$\Delta$ is the test-minus-training difference in percentage points.}
\label{tab:data}
\resizebox{\columnwidth}{!}{%
\begin{tabular}{@{}lrrrrrrr@{}}
\toprule
& \multicolumn{3}{c}{Training split}
& \multicolumn{3}{c}{Test split}
& \\
\cmidrule(lr){2-4}
\cmidrule(lr){5-7}
Corpus
& Sources & Summaries & Supported rate
& Sources & Summaries & Supported rate
& $\Delta$ (pp) \\
\midrule
CoGenSumm
& 107 & 535   & 0.493
& 100 & 400   & 0.780
& $+28.7$ \\

RAGTruth
& 499 & 2,983 & 0.710
& 150 & 900   & 0.782
& $+7.2$ \\

UniSumEval
& 135 & 1,089 & 0.766
& 45  & 367   & 0.747
& $-1.9$ \\

FRANK
& 149 & 669   & 0.158
& 350 & 1,569 & 0.164
& $+0.5$ \\
\bottomrule
\end{tabular}%
}
\end{table}

\subsection{Verifier Benchmark and Routing Pool}

\begin{table*}[t]
\centering
\small
\setlength{\tabcolsep}{4pt}
\renewcommand{\arraystretch}{1.05}
\caption{Threshold-selection results under Protocol~B. Thresholds are
selected using validation data and evaluated on the test set.
$\bar{\tau}$ denotes the mean selected threshold across runs. AUROC,
AUPRC, latency, and hypervolume are threshold-independent and therefore
remain unchanged. The validation-MCC rule is used in all other experiments.}
\label{tab:threshold}
\resizebox{\textwidth}{!}{%
\begin{tabular}{@{}lrrrrrrrrr@{}}
\toprule
Selection rule
& $\bar{\tau}$ & AUROC & AUPRC & BAcc & F1
& ms & HV & MCC & Accuracy \\
\midrule
Fixed ($\tau=0.5$)
& 0.500 & 0.8226 & 0.8352
& \textbf{0.7469} & 0.7121
& 106.1 & 0.5766
& \textbf{0.5125} & \textbf{0.7413} \\

Validation MCC \textbf{(default)}
& 0.545 & 0.8226 & 0.8352
& 0.7415 & 0.7089
& 106.1 & 0.5766
& 0.5061 & 0.7365 \\

Youden's $J$
& 0.732 & 0.8226 & 0.8352
& 0.7289 & 0.7600
& 106.1 & 0.5766
& 0.4694 & 0.7325 \\

Conformal ($\delta=0.1$)
& 0.799 & 0.8226 & 0.8352
& 0.7138 & \textbf{0.7624}
& 106.1 & 0.5766
& 0.4499 & 0.7202 \\
\bottomrule
\end{tabular}%
}
\end{table*}

Our benchmark covers heterogeneous factuality verifiers spanning
classification, alignment, retrieval-based fact checking, and generative
judging. Table~\ref{tab:main} lists the systems used in the main benchmark,
and Appendix~\ref{sec:verifier-runtime} provides architectural and runtime
details. The broader candidate inventory is used in the routing-pool
provenance analysis in Appendix~\ref{sec:pool-provenance}.

The deployed routing pool is fixed to three complementary systems:
FactCC, Lettuce-v2, and Granite-Guardian-3.1-2B. These models differ
substantially in architecture, predictive behavior, and serving cost, making
them suitable actions for testing cost-aware routing. All other verifiers are
evaluated as fixed baselines and are never available as actions to the main
router.

\paragraph{Routing-pool selection.}
The verifier action space is selected using only the Protocol~B training and
validation data. Starting from 15 candidate verifier configurations, we
enumerate all $\binom{15}{2}=105$ two-member and
$\binom{15}{3}=455$ three-member pools. Candidate pools are screened under
latency budgets
$\{100,150,200,250,300,400,600\}$\,ms, retaining the
highest-validation-AUROC pool satisfying each budget. Budget-level finalists
are then compared using a joint quality--cost criterion.

This procedure selects
\{FactCC, Lettuce-v2, Granite-Guardian-3.1-2B\},
which is frozen before final test evaluation. No Protocol~B test labels,
verifier scores, latencies, or evaluation results are used during
pool selection. Appendix~\ref{sec:pool-provenance} provides the complete
selection and sensitivity analysis.

\subsection{Evaluation Protocols}
\label{sec:evaluation-protocols}

We use two complementary evaluation protocols. 
\textbf{Protocol A} uses a grouped ten-fold $8/1/1$ rotation over the pooled
collection. In each
rotation, eight folds form the fit partition, one fold is used for validation,
and one fold is held out for evaluation. Stage-one calibration, verifier
costs, routing targets, and routing heads are estimated on the fit folds;
$\beta$, stage-two calibration, and the decision threshold are selected on
the validation fold. All fitted objects are then frozen before evaluation.
After ten rotations, every example has exactly one out-of-fold prediction.
The procedure is repeated over ten random seeds.

\textbf{Protocol B} follows the dataset-provided train/validation/test partitioning
for all fitted components and verifier-pool selection. The designated
training portion is used to fit stage-one calibration, routing targets,
verifier costs, and routing heads; the designated validation portion is used
to select $\beta$, fit stage-two calibration, choose the decision threshold,
and select the verifier action space. The designated test portion is used
only for final evaluation.

Latency is measured at batch size one on a single NVIDIA GB10 system with
CUDA 13.0. Models are preloaded before timing, so model-loading time is
excluded consistently for all systems. We use warm-up executions before
measurement and synchronize GPU execution around timed regions. Reported
end-to-end latency includes feature extraction, routing, calibration, and the
verifier call or calls actually made unless a table explicitly states a
narrower timing convention.

\subsection{Baselines}

The primary baselines are \emph{fixed verifiers}: each factuality evaluator
is applied to every candidate summary without routing. These baselines
represent the conventional deployment setting in which one verifier is
chosen globally.

We additionally use controls that isolate the value of the routing decision.
\emph{Random routing} preserves the verifier-use proportions of
\ours{} but randomly assigns instances to actions, thereby maintaining a
similar cost profile while destroying instance-specific selection.
\emph{Oracle routing} selects the verifier with the highest true relative
quality for each instance. Because this requires the gold label, it is not
deployable and serves only as an upper bound on verifier assignment.

As a direct adaptive-routing baseline, we implement a task-adapted version
of ADR from HalluScan
\citep{cherif2026halluscansystematicbenchmarkdetecting}. ADR predicts a single detector-independent
hallucination-risk score from inexpensive input features and uses two learned
thresholds to route examples among three verifier tiers ordered by
training-set performance. We use the same three-verifier pool as \ours{}
and evaluate the no-latency-budget variant, denoted ADR-v1, which invokes
exactly one verifier per summary. This provides a matched pre-call,
single-verifier comparison: ADR routes from a single predicted risk score,
whereas \ours{} predicts verifier-specific relative quality and explicitly
incorporates serving cost into action selection. Full implementation details are provided in
Appendix~\ref{sec:adr}.

To compare pre-call routing with adaptive post-call computation, we evaluate
three cascade strategies---low-confidence escalation, disagreement-based
escalation, and learned deferral---as well as second-call strategies that
trigger on routing-head margin, cost-discounted margin, or verifier
confidence. These methods may invoke more than one verifier per summary,
whereas \ours{} and ADR-v1 each invoke exactly one verifier.

The remaining ablations modify one component at a time, including verifier
pool membership, routing features, supervision targets, the cost term, and
the two calibration stages. Unless explicitly stated otherwise, all other
components are kept fixed.

\subsection{Evaluation Metrics}
\label{sec:metrics}

Let $q_i\in[0,1]$ denote the calibrated probability that example $i$ is
supported. We report AUROC as the primary quality metric and AUPRC with unsupported
treated as the positive class, using $1-q_i$ as the corresponding score. We additionally report
balanced accuracy (BAcc) and F1.

For threshold-dependent metrics, the decision threshold is selected on the
validation split by maximizing Matthews correlation coefficient (MCC),
\[
\tau^\star=\arg\max_{\tau}\mathrm{MCC}(\tau),
\]
and is then applied unchanged to the corresponding test split.

Inference efficiency is measured by mean wall-clock latency per summary in
milliseconds. Our primary quality--cost analysis considers AUROC jointly with
latency through the empirical Pareto frontier. We additionally report
\[
\mathrm{HV}
=
(2\,\mathrm{AUROC}-1)
\left(1-\frac{\mathrm{ms}}{1000}\right),
\]
which summarizes quality and latency relative to a fixed
$1000$\,ms reference budget.

For calibration analyses, we report expected calibration error (ECE) using
15 equal-width bins and the Brier score,
\[
\mathrm{Brier}
=
\frac{1}{n}\sum_{i=1}^{n}(q_i-y_i)^2.
\]
Lower values indicate better calibration for both metrics.

\subsection{Statistical Testing}
\label{sec:statistical-testing}

We assess AUROC differences using paired cluster bootstrap resampling at the
source-document level. For each protocol, we draw 2,000 bootstrap replicates
with replacement over source documents, retaining all summaries associated
with each sampled document. The same bootstrap samples are used for all
systems, so every comparison is paired. Within each replicate, the AUROC
difference is computed for each of the ten random seeds and then averaged
across seeds, matching the aggregation used for the reported point estimates.

We report nominal 95\% percentile confidence intervals. For the predefined
baseline-comparison family, we additionally control the family-wise error
rate using a two-sided Bonferroni correction over 17 comparisons: 15
fixed-verifier configurations, the no-verifier control, and ADR-v1. Thus,
the per-comparison significance level is
$\alpha_B=0.05/17$. Table~\ref{tab:significance} reports the ten
fixed verifiers shown in Table~\ref{tab:main} together with ADR-v1; a dagger denotes significance after the Bonferroni correction. Statistical testing is
performed for AUROC only.
These intervals quantify test-sample uncertainty conditional on the selected
routing pool; Appendix~\ref{sec:pool-provenance} separately reports
pool-selection and alternative-selection sensitivity analyses.

\begin{table*}[t]
\centering
\small
\setlength{\tabcolsep}{4pt}
\caption{Paired AUROC comparisons between \ours{} and the principal
baselines. $\Delta$AUROC is \ours{} minus the baseline, averaged over ten
seeds. Intervals are nominal 95\% confidence intervals from 2,000 paired
source-document bootstrap replicates. $\dagger$ denotes significance after
a two-sided Bonferroni correction over the 17 predefined comparisons in the
broader benchmark.}
\label{tab:significance}
\vspace{2pt}
\begin{tabular}{@{}lrcrc@{}}
\toprule
& \multicolumn{2}{c}{Protocol A}
& \multicolumn{2}{c}{Protocol B} \\
\cmidrule(lr){2-3}\cmidrule(lr){4-5}
Baselines
& $\Delta$AUROC & 95\% CI
& $\Delta$AUROC & 95\% CI \\
\midrule
\multicolumn{5}{@{}l}{\textit{Routing-pool members}} \\
\quad Granite-Guardian-3.1-2B
& $+0.0531^{\dagger}$ & $[+0.041,+0.066]$
& $+0.0267^{\dagger}$ & $[+0.010,+0.043]$ \\
\quad Lettuce-v2
& $+0.1811^{\dagger}$ & $[+0.168,+0.194]$
& $+0.2230^{\dagger}$ & $[+0.204,+0.243]$ \\
\quad FactCC
& $+0.2609^{\dagger}$ & $[+0.245,+0.276]$
& $+0.2517^{\dagger}$ & $[+0.225,+0.280]$ \\
\addlinespace
\multicolumn{5}{@{}l}{\textit{Fixed verifiers outside the routing pool}} \\
\quad Qwen3-30B
& $+0.0244^{\dagger}$ & $[+0.013,+0.036]$
& $-0.0113$ & $[-0.028,+0.006]$ \\
\quad AlignScore
& $+0.0122$ & $[+0.001,+0.023]$
& $+0.0109$ & $[-0.006,+0.029]$ \\
\quad FactCG
& $+0.0383^{\dagger}$ & $[+0.024,+0.052]$
& $+0.0426^{\dagger}$ & $[+0.021,+0.064]$ \\
\quad WeCheck
& $+0.0599^{\dagger}$ & $[+0.046,+0.073]$
& $+0.0534^{\dagger}$ & $[+0.034,+0.074]$ \\
\quad FactKB
& $+0.1190^{\dagger}$ & $[+0.106,+0.133]$
& $+0.0597^{\dagger}$ & $[+0.042,+0.079]$ \\
\quad MiniCheck-FT5
& $+0.0921^{\dagger}$ & $[+0.078,+0.107]$
& $+0.0835^{\dagger}$ & $[+0.061,+0.106]$ \\
\quad HHEM
& $+0.1688^{\dagger}$ & $[+0.155,+0.183]$
& $+0.1573^{\dagger}$ & $[+0.140,+0.176]$ \\

\multicolumn{5}{l}{\textit{Adaptive pre-call routing baseline}} \\
\quad ADR-v1
& +0.0259$^\dagger$ & [+0.0169,+0.0352]
& +0.0257$^\dagger$ & [+0.0109,+0.0419] \\
\bottomrule
\end{tabular}
\end{table*}

Under Protocol~A, \ours{} significantly outperforms nine of the ten fixed
verifiers shown in Table~\ref{tab:main} after Bonferroni correction;
AlignScore is the only exception. Under Protocol~B, the differences relative
to Qwen3-30B and AlignScore are not significant after correction, whereas
\ours{} significantly outperforms the remaining eight fixed verifiers,
including all three members of its routing pool. A nominal 95\% interval may
exclude zero without receiving a dagger because the significance marker uses
the stricter Bonferroni-adjusted level.

\FloatBarrier

\section{Additional Method Details}
\label{sec:method-details}

\subsection{Pre-Call Feature Definitions}
\label{sec:features}

\begin{table*}[t]
\centering
\small
\setlength{\tabcolsep}{5pt}
\renewcommand{\arraystretch}{1.12}
\caption{Input features available to the routing head before verifier
inference. Feature indices correspond to Section~\ref{sec:routing}. All features are
computed from the source document and candidate summary using lightweight
text processing and retrieval.}
\label{tab:features}
\begin{tabular}{@{}clp{3.4cm}p{10.2cm}@{}}
\toprule
Index & & Feature & Definition \\
\midrule
$x_1$ && Structured-line ratio
& Fraction of source lines resembling headings, list items, table rows,
or field--value records. \\

$x_2$ && BM25 top-3 mean
& Mean of the three highest BM25 scores obtained by matching the candidate
summary against individual source sentences. \\

$x_3$ && Entity coverage
& Fraction of entity mentions in the candidate summary that also occur
in the source document. \\

$x_4$ && Entity--value colocation
& Fraction of summary entity--value pairs for which the retrieved source
evidence jointly supports both the entity and its associated value. \\

$x_5$ && Year count
& Number of year mentions in the candidate summary. \\

$x_6$ && Conflicting-value rate
& Fraction of summary entity--value pairs whose retrieved evidence contains
the same entity paired with a different value. \\
\bottomrule
\end{tabular}
\end{table*}

Table~\ref{tab:features} gives the six inexpensive features
available to the routing head before verifier inference. All features are
computed solely from the source document and candidate summary using
lightweight text processing and retrieval; the feature vector contains no
corpus identifier, dataset metadata, gold label, or verifier output.

The features capture complementary aspects of source--summary structure and
evidence support. $x_1$ measures structural regularity in the source, while
$x_2$ captures lexical alignment through BM25 retrieval. $x_3$--$x_4$
measure whether summary entities and associated values are supported by the
source, and $x_5$--$x_6$ capture simple numerical cues and conflicting
entity--value evidence. Because every feature is available before any
verifier is called, computing them preserves the pre-call nature of the
routing decision.

\subsection{Routing Objective and Cost Selection}
\label{sec:cost-details}

Conceptually, pre-call routing can be viewed as selecting a policy that
maximizes expected factuality quality subject to an evaluation-cost
constraint:
\begin{equation}
\begin{aligned}
\max_{\pi}\quad&
\mathbb{E}_{x}\left[\log q(\pi(x),x)\right] \\
\text{s.t.}\quad&
\mathbb{E}_{x}\left[c_{\pi(x)}\right]\leq B,
\end{aligned}
\end{equation}
where $q(j,x)$ denotes the quality obtained by assigning instance $x$ to
verifier $j$, and $c_j$ is its measured serving cost.

The deployed system does not assume that a target budget $B$ is known or
explicitly solve for its corresponding Lagrange multiplier. Instead,
Equation~\ref{eq:utility} uses the cost-strength parameter $\beta$ to trace
candidate quality--cost operating points.

Let $A(\beta)$ and $L(\beta)$ denote validation AUROC and mean latency,
respectively. We select
\begin{equation}
\beta^*
=
\arg\min_{\beta}
\left\{
L(\beta)\!:
A(\beta)\geq
\max_{\beta'}A(\beta')-\epsilon
\right\}.
\label{eq:beta-selection}
\end{equation}
We use $\epsilon=0.005$ and
\[
\beta\in
\{0,0.1,0.2,0.4,0.6,0.8,1.2,1.6,2.4,3.2\}.
\]
Changing $\beta$ changes only the deployment operating point and does not
require retraining the routing heads.

\subsection{Post-Routing Calibration}
\label{sec:calibration-details}

Per-verifier Platt scaling calibrates each verifier marginally, but routing changes the distribution of observed verifier outputs because verifier selection depends on the instance features. The routed scores therefore come from different verifiers for different inputs and need not remain calibrated.

Let
\begin{equation}
p_i^{(1)}=C_{i,j_i^*}
\end{equation}
denote the stage-one calibrated output of the selected verifier. On the
validation partition, we fit a non-decreasing isotonic regression map $g$:
\begin{equation}
p_i^{(2)}=g\!\left(p_i^{(1)}\right).
\end{equation}
The final factuality probability is $p_i^{(2)}$.

Stage-two calibration primarily targets probability calibration rather than
ranking quality. Because isotonic regression is non-decreasing but can create
ties, it may slightly change AUROC. The same validation-fitted procedure is
applied to fixed-verifier baselines wherever calibrated probabilities are
evaluated.

\subsection{Training and Online Inference}
\label{sec:training-details}

All fitted objects are estimated without access to the corresponding test
labels. On the fit partition, we estimate the per-verifier Platt parameters,
training-side verifier costs, relative-quality targets, and Random Forest
routing heads. On the validation partition, we select $\beta^*$, fit the
post-routing isotonic calibration map, and select the decision threshold
$\tau^*$. These objects are frozen before test evaluation.

For a new source--summary pair, online inference consists of:
\begin{enumerate}
    \item computing the six inexpensive features $\phi_i$;
    \item predicting $\widehat{T}_{ij}$ for each available verifier;
    \item selecting $j_i^*$ using Equation~\ref{eq:route}; and
    \item executing only verifier $j_i^*$ and calibrating its output.
\end{enumerate}

No verifier output is observed before routing, so the deployed system invokes
exactly one factuality verifier per summary. The offline verifier-score matrix
used for cached policy analysis is not required at deployment time;
Appendix~\ref{sec:live-execution} compares cached replay with live
end-to-end execution.

Verifier availability is not assumed to be complete. If verifier $j$ does
not produce a valid score for instance $i$, that row contributes no
supervision to head $j$, and $j$ is excluded from $\mathcal{A}(x_i)$ when
constructing $Q_i^{\max}$ and during routing.

\subsection{Training-Scale and Forest-Size Sensitivity}
\label{sec:convergence}

\begin{figure*}[t]
\centering
\includegraphics[width=0.86\textwidth]{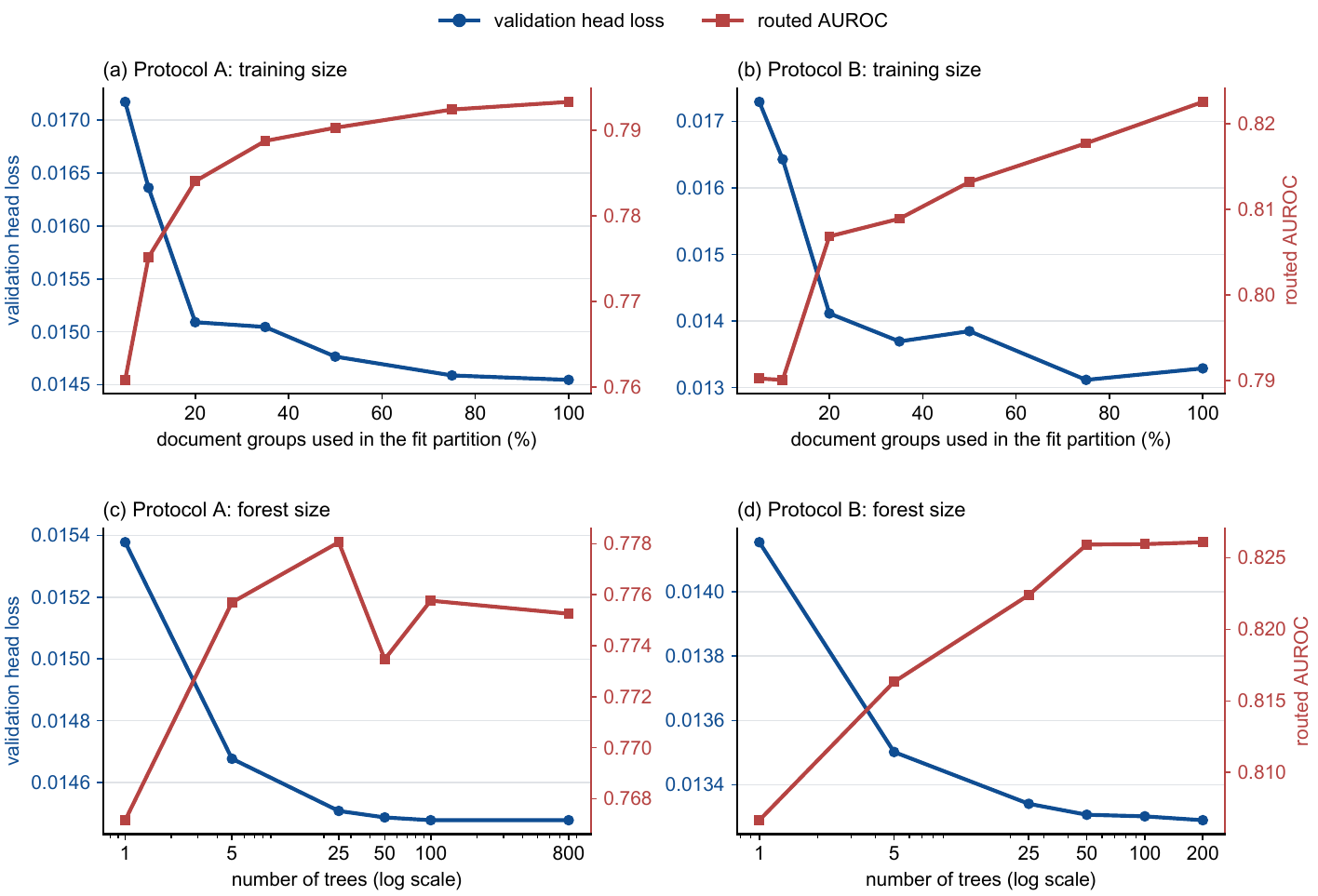}
\caption{Convergence diagnostics over training-data scale and forest size.
    Panels (a)--(b) vary the fraction of fit-partition document groups used
    to train the routing heads, while panels (c)--(d) vary the number of
    trees in the Random Forest. Blue denotes validation head loss and red
    denotes routed AUROC; the two quantities use separate vertical axes.}
\label{fig:convergence}
\end{figure*}

We further examine whether routing performance is sensitive to the amount of
training data available to the routing heads or to the size of the Random
Forest ensemble. Figure~\ref{fig:convergence} reports both validation head
loss and the resulting routed AUROC under Protocols~A and~B.

Increasing the fraction of fit-partition document groups consistently reduces
validation head loss and generally improves routed AUROC. The largest changes
occur when moving away from very small training fractions, after which the
curves show diminishing improvements. This pattern is visible under both
protocols, although Protocol~B continues to benefit modestly from additional
training data at the largest fractions.

The forest-size sweep shows a similar stabilization pattern. Validation head
loss decreases rapidly when moving from a single tree to a modest ensemble and
changes little thereafter. Routed AUROC likewise reaches a stable region once
the forest contains a moderate number of trees. Protocol~A exhibits some
small non-monotonic variation at larger forest sizes, but substantially larger
forests do not produce a consistent improvement. Overall, these diagnostics
suggest that the routing results are not driven by an unusually small or
underfit forest and that the routing heads operate in a relatively stable
training regime.

\FloatBarrier

\section{Verifier Inventory and Runtime Structure}
\label{sec:verifier-runtime}

\begin{table*}[t]
\centering
\scriptsize
\setlength{\tabcolsep}{3.5pt}
\renewcommand{\arraystretch}{1.08}
\caption{Notation used in the complexity analysis and in
Tables~\ref{tab:complex-params} and~\ref{tab:complex-formula}.}
\label{tab:complex-symbols}
\begin{tabular}{
@{}
>{\raggedright\arraybackslash}p{1.9cm}
>{\raggedright\arraybackslash}p{5.5cm}
>{\raggedright\arraybackslash}p{1.9cm}
>{\raggedright\arraybackslash}p{5.5cm}
@{}}
\toprule
Symbol & Meaning & Symbol & Meaning \\
\midrule

$i,j,r$
& Instance, verifier, and source-window indices
& $\widehat{j}_i$
& Single verifier selected by the router for instance $i$ \\

$j'$
& Taxonomy-head index paired with the Lettuce-v2 detector indexed by $j$
& $z_i$
& Indicator that the Lettuce-v2 detector returns at least one span \\

$m_i,b_i$
& Source and summary token counts under the lightweight feature tokenizer
& $m_{ij},b_{ij}$
& Source and summary token counts under verifier $j$'s tokenizer \\

$e_j(b_{ij})$
& Summary, template, and special tokens when the source is empty
& $\Lambda_{ij},\Lambda_{ij}^{(r)}$
& Lengths of the full prompt and the $r$-th window prompt \\

$\bar{\Lambda}_{ij}$
& Longest window in a batch, and hence the padded batch length
& $\Lambda_i^{\mathrm{tax}}$
& Input length of the Lettuce-v2 taxonomy head \\

$M_j$
& Per-forward input-length cap used by verifier $j$
& $o_{ij}$
& Token overlap between adjacent source windows \\

$\widetilde{C}_{ij},C_{ij}$
& Nominal and code-emitted source-window counts
& $P_i,G_i$
& Lettuce-v2 source segments and greedily packed detector groups \\

$n_{s,i},n_{b,i}$
& Sentence counts of the source and candidate summary
& $s_i,B_i$
& Source sentences per AlignScore block and resulting block count \\

$W_i$
& Source word count used for AlignScore blocking
& $q_i$
& Number of distinct summary terms entering BM25 \\

$|R_i^{ev}|,H_i^{ev}$
& Number of summary entity--value pairs and total evidence text rescanned
for those pairs
& $g_{ij},t$
& Cached decoding steps after prefill and the current decoding-step index \\

$a_{ij}$
& Number of generative-API requests for instance $i$ and verifier $j$
& &
\\

\midrule

$L_j$
& Number of model layers
& $d_j$
& Hidden width \\

$d_j^{Q},d_j^{KV}$
& Total Q/O and K/V projection widths
& $u_j$
& Effective FFN width: $d_{\mathrm{ff},j}$ for a dense model and
$\kappa_j d_{e,j}$ for a mixture-of-experts model \\

$k_j$
& Number of DeBERTa relative-position buckets
& $V_j$
& Vocabulary size \\

$L_j^{g},L_j^{\ell},w_j$
& Numbers of global- and local-attention layers and local-window width
& $E_j,\kappa_j,d_{e,j}$
& Total experts, experts activated per token, and per-expert FFN width \\

\midrule

$R_{ij},A_{ij}$
& Forward items and serial model calls for one instance
& $B_{\mathrm{RF}},D_{\mathrm{RF}}$
& Number of trees and maximum depth of each random-forest head \\

$N_j,N_{\mathrm{val}}$
& Training rows for head $j$ and validation-row count
& $|\mathcal{B}|$
& Size of the candidate grid for $\beta$ \\

$\mathcal{C}_{\mathrm{feat}}(i)$
& Leading cost of computing the six routing features
& $\mathcal{C}_j(i)$
& Leading cost of verifier $j$ on instance $i$ \\

$\mathcal{C}_{\mathrm{sys}}(i)$
& Leading online cost of the full routed system on instance $i$
& &
\\

\bottomrule
\end{tabular}
\end{table*}

\begin{table*}[t]
\centering
\scriptsize
\setlength{\tabcolsep}{4pt}
\renewcommand{\arraystretch}{1.06}
\caption{Architecture and execution parameters for the ten verifier
systems. Lettuce-v2 contains separate detector and taxonomy heads, which
are listed independently because they have different input limits and
execution counts.}
\label{tab:complex-params}
\resizebox{\textwidth}{!}{%
\begin{tabular}{@{}lrrrrrrrrr@{}}
\toprule
Verifier
& Parameters
& $L_j$
& $d_j$
& $d_j^{Q}$
& $d_j^{KV}$
& $u_j$
& $V_j$
& $M_j$
& $R_{ij}$ \\
\midrule

\multicolumn{10}{@{}l}{\itshape Windowed encoders} \\

FactCC
& 109.5M & 12 & 768 & --- & --- & 3,072 & --- & 512
& $C_{ij}$ \\

FactKB
& 124.6M & 12 & 768 & --- & --- & 3,072 & --- & 512
& $C_{ij}$ \\

HHEM
& 109.6M & 12 & 768 & --- & --- & 2,048 & --- & 512
& $C_{ij}$ \\

WeCheck
& 435.1M & 24 & 1,024 & --- & --- & 4,096 & --- & 512
& $C_{ij}$ \\

FactCG
& 435.1M & 24 & 1,024 & --- & --- & 4,096 & --- & 2,048
& $C_{ij}$ \\

MiniCheck-FT5
& 783.2M & 24 & 1,024 & --- & --- & 2,816 & 32,128 & 2,048
& $C_{ij}$ \\

\addlinespace[2pt]
\multicolumn{10}{@{}l}{\itshape Cartesian-product and grouped verifiers} \\

AlignScore
& 408.0M & 24 & 1,024 & --- & --- & 4,096 & --- & 512
& $B_i n_{b,i}$ \\

Lettuce-v2 detector
& 307.5M & 22 & 768 & --- & --- & 1,152 & --- & 4,096
& $G_i$ \\

Lettuce-v2 taxonomy
& 306.9M & 22 & 768 & --- & --- & 1,152 & --- & 1,024
& $z_i$ \\

\addlinespace[2pt]
\multicolumn{10}{@{}l}{\itshape Generative verifiers} \\

Granite-Guardian-3.1-2B
& 2.53B & 40 & 2,048 & 2,048 & 512 & 8,192 & 49,155 & 16,384
& $1+g_{ij}$ \\

Qwen3-30B
& 30.53B & 48 & 2,048 & 4,096 & 512 & 6,144 & 151,936 & 16,384
& $1+g_{ij}$ \\

\bottomrule
\end{tabular}%
}

\vspace{3pt}
\begin{minipage}{\textwidth}
\scriptsize
\raggedright
\textit{Notes.}
The encoder models run in FP32, Granite-Guardian-3.1-2B in BF16, and
Qwen3-30B in FP8. For WeCheck and FactCG, $k_j=256$. For Lettuce-v2,
$L_j^{g}=8$, $L_j^{\ell}=14$, and $w_j=128$. For Qwen3-30B,
$(E_j,\kappa_j,d_{e,j})=(128,8,768)$. Granite-Guardian-3.1-2B is dense,
so its router term is omitted, equivalently setting $E_j=0$ in
Table~\ref{tab:complex-formula}. The median number of post-prefill
decoding steps, $g_{ij}$, is 2 for Granite-Guardian-3.1-2B and 4 for
Qwen3-30B over the scoring frames consumed in these experiments.

The Lettuce-v2 taxonomy head runs only when the detector returns at least
one span; this condition is represented by $z_i$. The emitted window count
$C_{ij}$ can exceed the closed-form count $\widetilde{C}_{ij}$ because a
window that exceeds its input cap after detokenization is shrunk and
re-split. AlignScore runs in a separate process and software environment;
its forward-item count, $B_i n_{b,i}$, is therefore obtained from the
upstream package rather than from the counters emitted by the other runs.
\par
\end{minipage}
\end{table*}

\begin{table*}[t]
\centering
\scriptsize
\setlength{\tabcolsep}{4pt}
\renewcommand{\arraystretch}{1.06}
\caption{Leading symbolic compute cost per candidate summary for each
verifier. The expressions retain architecture-dependent coefficients but
exclude implementation-specific overhead such as kernel launch, data
transfer, process startup, and API latency.}
\label{tab:complex-formula}
\begin{tabular}{@{}p{2.3cm}p{12.6cm}@{}}
\toprule
Verifier & \multicolumn{1}{c}{$\mathcal{C}_j(i)$} \\
\midrule

\textit{Encoder template}
&
$\displaystyle
\sum_{r=1}^{C_{ij}}
L_j\Bigl[
 \underbrace{4\Lambda d^{2}}_{\pr{\text{\scriptsize Q/K/V/O projections}}}
+\underbrace{2\Lambda^{2}d}_{\at{\text{\scriptsize self-attention}}}
+\underbrace{4\Lambda kd}_{\po{\text{\scriptsize disentangled position}}}
+\underbrace{c\Lambda du}_{\fn{\text{\scriptsize FFN},\,c\in\{2,3\}}}
\Bigr]$
\\[12pt]

\midrule
\multicolumn{2}{@{}l@{}}{\itshape Windowed encoders} \\[2pt]

FactCC
&
$\displaystyle
\sum_{r=1}^{C_{ij}}
L_j\Bigl[
 \pr{4\Lambda_{ij}^{(r)}d_j^{2}}
+\at{2\bigl(\Lambda_{ij}^{(r)}\bigr)^{2}d_j}
+\fn{2\Lambda_{ij}^{(r)}d_ju_j}
\Bigr]$
\\[5pt]

FactKB
&
$\displaystyle
\sum_{r=1}^{C_{ij}}
L_j\Bigl[
 \pr{4\Lambda_{ij}^{(r)}d_j^{2}}
+\at{2\bigl(\Lambda_{ij}^{(r)}\bigr)^{2}d_j}
+\fn{2\Lambda_{ij}^{(r)}d_ju_j}
\Bigr]$
\\[5pt]

HHEM
&
$\displaystyle
\sum_{r=1}^{C_{ij}}
L_j\Bigl[
 \pr{4\Lambda_{ij}^{(r)}d_j^{2}}
+\at{2\bigl(\Lambda_{ij}^{(r)}\bigr)^{2}d_j}
+\fn{3\Lambda_{ij}^{(r)}d_ju_j}
\Bigr]$
\\[5pt]

WeCheck
&
$\displaystyle
\sum_{r=1}^{C_{ij}}
L_j\Bigl[
 \pr{4\Lambda_{ij}^{(r)}d_j^{2}}
+\at{2\bigl(\Lambda_{ij}^{(r)}\bigr)^{2}d_j}
+\po{4\Lambda_{ij}^{(r)}k_jd_j}
+\fn{2\Lambda_{ij}^{(r)}d_ju_j}
\Bigr]$
\\[5pt]

FactCG
&
$\displaystyle
\sum_{r=1}^{C_{ij}}
L_j\Bigl[
 \pr{4\Lambda_{ij}^{(r)}d_j^{2}}
+\at{2\bigl(\Lambda_{ij}^{(r)}\bigr)^{2}d_j}
+\po{4\Lambda_{ij}^{(r)}k_jd_j}
+\fn{2\Lambda_{ij}^{(r)}d_ju_j}
\Bigr]$
\\[5pt]

MiniCheck-FT5
&
$\displaystyle
C_{ij}\Bigl\{
L_j\bigl[
 \pr{4\bar{\Lambda}_{ij}d_j^{2}}
+\at{2\bar{\Lambda}_{ij}^{2}d_j}
+\fn{3\bar{\Lambda}_{ij}d_ju_j}
\bigr]
+L_j\bigl[
 \pr{4d_j^{2}+2\bar{\Lambda}_{ij}d_j^{2}}
+\at{2\bar{\Lambda}_{ij}d_j}
+\fn{3d_ju_j}
\bigr]
+\hd{d_jV_j}
\Bigr\}$
\\[6pt]

\addlinespace[1pt]
\multicolumn{2}{@{}l@{}}{\itshape Cartesian-product and grouped verifiers} \\[2pt]

AlignScore
&
$\displaystyle
B_i n_{b,i}\,L_j
\Bigl[
 \pr{4M_jd_j^{2}}
+\at{2M_j^{2}d_j}
+\fn{2M_jd_ju_j}
\Bigr]$
\\[5pt]

Lettuce-v2
&
$\displaystyle
\sum_{r=1}^{G_i}
\Bigl\{
L_j\bigl[
 \pr{4\Lambda_{ij}^{(r)}d_j^{2}}
+\fn{3\Lambda_{ij}^{(r)}d_ju_j}
\bigr]
+\at{
2d_j\bigl[
L_j^{g}\bigl(\Lambda_{ij}^{(r)}\bigr)^{2}
+L_j^{\ell}w_j\Lambda_{ij}^{(r)}
\bigr]}
\Bigr\}$
\newline
$\displaystyle\quad
+z_i
\Bigl\{
L_{j'}\bigl[
 \pr{4\Lambda_i^{\mathrm{tax}}d_{j'}^{2}}
+\fn{3\Lambda_i^{\mathrm{tax}}d_{j'}u_{j'}}
\bigr]
+\at{
2d_{j'}\bigl[
L_{j'}^{g}\bigl(\Lambda_i^{\mathrm{tax}}\bigr)^{2}
+L_{j'}^{\ell}w_{j'}\Lambda_i^{\mathrm{tax}}
\bigr]}
\Bigr\}$
\\[6pt]

\addlinespace[1pt]
\multicolumn{2}{@{}p{\textwidth}@{}}{
\itshape Generative verifiers.\upshape\
The following expressions have the same symbolic form. Their costs differ
through the architecture parameters in Table~\ref{tab:complex-params} and
the number of cached decoding steps $g_{ij}$.
}
\\[2pt]

Granite-Guardian-3.1-2B
&
$\displaystyle
L_j\Bigl[
 \pr{2\Lambda_{ij}d_jd_j^{Q}
     +2\Lambda_{ij}d_jd_j^{KV}}
+\at{\Lambda_{ij}^{2}d_j^{Q}}
+\fn{3\Lambda_{ij}d_ju_j}
+\ro{\Lambda_{ij}d_jE_j}
\Bigr]
+\hd{d_jV_j}$
\newline
$\displaystyle\quad
+\sum_{t=1}^{g_{ij}}
\Bigl\{
L_j\bigl[
 \pr{2d_jd_j^{Q}+2d_jd_j^{KV}}
+\at{2(\Lambda_{ij}+t)d_j^{Q}}
+\fn{3d_ju_j}
+\ro{d_jE_j}
\bigr]
+\hd{d_jV_j}
\Bigr\}$
\\[6pt]

Qwen3-30B
&
$\displaystyle
L_j\Bigl[
 \pr{2\Lambda_{ij}d_jd_j^{Q}
     +2\Lambda_{ij}d_jd_j^{KV}}
+\at{\Lambda_{ij}^{2}d_j^{Q}}
+\fn{3\Lambda_{ij}d_ju_j}
+\ro{\Lambda_{ij}d_jE_j}
\Bigr]
+\hd{d_jV_j}$
\newline
$\displaystyle\quad
+\sum_{t=1}^{g_{ij}}
\Bigl\{
L_j\bigl[
 \pr{2d_jd_j^{Q}+2d_jd_j^{KV}}
+\at{2(\Lambda_{ij}+t)d_j^{Q}}
+\fn{3d_ju_j}
+\ro{d_jE_j}
\bigr]
+\hd{d_jV_j}
\Bigr\}$
\\[6pt]

\bottomrule
\end{tabular}
\end{table*}

This section characterizes the runtime structure of the factuality verifiers
used in our experiments. Table~\ref{tab:complex-symbols} defines the
notation used throughout the analysis, including source and summary lengths,
window counts, model dimensions, decoding steps, and the number of model
calls executed for each instance. We distinguish these quantities because the
evaluated verifiers differ substantially in how they process a
source--summary pair: some use overlapping source windows, others construct
multiple source--summary blocks or groups, and generative verifiers additionally
incur autoregressive decoding.

Table~\ref{tab:complex-params} summarizes the architecture and
execution parameters used for the ten verifier systems. The encoder-based
systems range from approximately 110M to 783M parameters and primarily differ
in depth, hidden size, input limit, and windowing behavior. AlignScore operates
over multiple source--summary blocks, while Lettuce-v2 uses a detector followed
conditionally by a separate taxonomy head. Granite-Guardian-3.1-2B and
Qwen3-30B are generative verifiers and therefore include both prompt prefill
and cached decoding. The table reports the actual precision and execution
configuration used in our experiments.

Table~\ref{tab:complex-formula} gives the corresponding leading symbolic
compute cost per candidate summary. Rather than reducing every verifier to
parameter count alone, the expressions retain the quantities that determine
runtime for the observed input, including sequence length, number of windows
or groups, model dimensions, and decoding steps. They exclude
implementation-specific overhead such as kernel launch, data transfer,
process startup, and API latency. The analysis therefore explains the
structural sources of the large runtime differences observed in our empirical
latency measurements, while the measured wall-clock latency remains the cost
used by \ours{} for routing and evaluation.

Under Protocol~B, EfficientEval's mean end-to-end latency of
$106.1$\,ms per summary includes $78.8$\,ms for the selected verifier,
$27.3$\,ms for CPU feature extraction, and $0.031$\,ms for routing-head
inference. For comparison with online use, BART summary generation
(beam size 4) on the CNN/DailyMail test set takes about $0.90$\,s per summary
on the same NVIDIA GB10 at batch size 24, about eight times the
verification latency. If each generated summary is verified before it is
returned, verification therefore adds about one tenth of the request
latency.

\section{Complete Ablation Tables}
\label{sec:ablations}

This section reports the complete ablation results underlying the focused
analyses in Section~\ref{sec:results}. The appendix tables use the same
evaluation splits, seeds, calibration procedure, and metric definitions as the
main experiments.

Table~\ref{tab:abl-calib} isolates the two calibration stages.
Removing stage-one per-verifier Platt scaling substantially reduces AUROC
under both protocols, from $0.7933$ to $0.7610$ under Protocol~A and from
$0.8226$ to $0.7789$ under Protocol~B. In contrast, removing the final
isotonic calibration has little effect on ranking quality but substantially
worsens probability calibration: ECE increases from $0.0216$ to $0.1020$
under Protocol~A and from $0.0388$ to $0.1139$ under Protocol~B. This
distinction is expected because stage one affects the verifier-quality targets
used for routing, whereas stage two primarily calibrates the routed output
probability.

Table~\ref{tab:ablation-full} gives the complete set of controlled ablations
for routing, pool composition, input features, supervision targets, and
calibration. Each variant changes a single component relative to the full
system. The largest degradations arise when instance-specific routing is
destroyed or Granite-Guardian-3.1-2B is removed from the pool, while removing
the structured-line or BM25 features also produces a clear joint
quality--latency penalty. The full table further shows that some components
primarily affect predictive quality, whereas others mainly change serving
cost or calibration. These results motivate reporting both quality and
latency rather than evaluating routing decisions from AUROC alone.

\begin{table*}[t]
\centering
\small
\setlength{\tabcolsep}{4.5pt}
\renewcommand{\arraystretch}{1.06}
\caption{Calibration ablation results. We independently remove the
per-verifier Platt-scaling stage used before routing and the final isotonic
calibration stage applied to the routed output. ECE and Brier score evaluate
the probability scale rather than ranking performance; lower values are
better. All variants use the same validation-only threshold-selection
procedure.}
\label{tab:abl-calib}
\begin{tabular}{@{}lrrrrrrrr@{}}
\toprule
Variant
& AUROC & AUPRC & BAcc & F1 & ms & HV
& ECE $\downarrow$ & Brier $\downarrow$ \\
\midrule

\multicolumn{9}{@{}l}{\textit{Protocol~A}} \\

\quad EfficientEval (full)
& 0.7933 & 0.7838 & 0.7195 & 0.6586
& 112.5 & 0.5206 & 0.0216 & 0.1726 \\

\quad w/o stage-one Platt scaling
& 0.7610 & 0.6912 & 0.7214 & 0.6891
& 90.7 & 0.4746 & 0.0216 & 0.1908 \\

\quad w/o stage-two isotonic calibration
& 0.7908 & 0.7878 & 0.7198 & 0.6593
& 112.5 & 0.5162 & 0.1020 & 0.1866 \\

\addlinespace
\multicolumn{9}{@{}l}{\textit{Protocol~B}} \\

\quad EfficientEval (full)
& 0.8226 & 0.8352 & 0.7415 & 0.7089
& 106.1 & 0.5766 & 0.0388 & 0.1685 \\

\quad w/o stage-one Platt scaling
& 0.7789 & 0.7567 & 0.7191 & 0.7407
& 72.9 & 0.5171 & 0.0530 & 0.1917 \\

\quad w/o stage-two isotonic calibration
& 0.8261 & 0.8562 & 0.7383 & 0.7155
& 106.1 & 0.5829 & 0.1139 & 0.1854 \\

\bottomrule
\end{tabular}
\end{table*}

\begin{table*}[p]
\centering
\fontsize{6.5pt}{7.1pt}\selectfont
\setlength{\tabcolsep}{2.2pt}
\renewcommand{\arraystretch}{0.96}

\caption{Complete ablation results under Protocols~A and~B. Each variant
modifies one design choice, removes one component, or restricts the available
inputs relative to the full EfficientEval system. Higher values are better
except for latency (\textit{ms}), ECE, and Brier score.}
\label{tab:ablation-full}

\begin{tabular*}{\textwidth}{
@{\extracolsep{\fill}}
>{\raggedright\arraybackslash}p{5.8cm}
rrrrrrrr
@{}
}
\toprule
Variant
& AUROC & AUPRC & BAcc & F1 & ms & HV
& ECE $\downarrow$ & Brier $\downarrow$ \\
\midrule


\multicolumn{9}{@{}l}{\textbf{Protocol~A}} \\

\multicolumn{9}{@{}l}{\quad\textit{Reference}} \\
\quad\quad EfficientEval (full system)
& 0.7933 & 0.7838 & 0.7195 & 0.6586
& 112.5 & 0.5206 & 0.0216 & 0.1726 \\

\addlinespace[2pt]
\multicolumn{9}{@{}l}{\quad\textit{Routing rule}} \\
\quad\quad Cost term removed ($\beta=0$)
& 0.7574 & 0.7513 & 0.6943 & 0.5971
& 189.6 & 0.4172 & 0.0220 & 0.1864 \\

\quad\quad Random routing, refitted
& 0.6501 & 0.6152 & 0.5952 & 0.3984
& 131.7 & 0.2606 & 0.0264 & 0.2229 \\

\quad\quad Random routing at serving time
& 0.6435 & 0.6005 & 0.5949 & 0.5143
& 126.3 & 0.2508 & 0.1260 & 0.2428 \\

\addlinespace[2pt]
\multicolumn{9}{@{}l}{\quad\textit{Verifier pool}} \\
\quad\quad FactCC removed; head refitted
& 0.7549 & 0.7460 & 0.6939 & 0.6007
& 189.6 & 0.4131 & 0.0205 & 0.1881 \\

\quad\quad Lettuce-v2 removed; head refitted
& 0.7430 & 0.7325 & 0.6690 & 0.5430
& 189.6 & 0.3938 & 0.0227 & 0.1931 \\

\quad\quad Granite-Guardian-3.1-2B removed; head refitted
& 0.6944 & 0.6588 & 0.6354 & 0.5090
& 88.9 & 0.3542 & 0.0208 & 0.2104 \\

\quad\quad FactCC masked at serving time
& 0.7263 & 0.7271 & 0.7053 & 0.6142
& 129.8 & 0.3938 & 0.0849 & 0.1944 \\

\quad\quad Lettuce-v2 masked at serving time
& 0.6976 & 0.6902 & 0.6177 & 0.5836
& 125.0 & 0.3459 & 0.1141 & 0.2178 \\

\quad\quad Granite-Guardian-3.1-2B masked at serving time
& 0.6909 & 0.6562 & 0.6422 & 0.5355
& 90.9 & 0.3470 & 0.0668 & 0.2152 \\

\quad\quad Cheap features only; no verifier called
& 0.7493 & 0.7311 & 0.6646 & 0.5356
& 33.4 & 0.4819 & 0.0202 & 0.1921 \\

\addlinespace[2pt]
\multicolumn{9}{@{}l}{\quad\textit{Routing features}} \\
\quad\quad $-x_1$: Structured-line ratio
& 0.7794 & 0.7650 & 0.7008 & 0.6296
& 120.0 & 0.4918 & 0.0238 & 0.1798 \\

\quad\quad $-x_2$: BM25 top-3 mean
& 0.7671 & 0.7635 & 0.7118 & 0.6311
& 160.4 & 0.4486 & 0.0227 & 0.1811 \\

\quad\quad $-x_3$: Entity coverage
& 0.7881 & 0.7781 & 0.7165 & 0.6534
& 110.4 & 0.5125 & 0.0217 & 0.1747 \\

\quad\quad $-x_4$: Entity--value colocation
& 0.7922 & 0.7829 & 0.7219 & 0.6624
& 114.6 & 0.5173 & 0.0218 & 0.1728 \\

\quad\quad $-x_5$: Year count
& 0.7929 & 0.7834 & 0.7200 & 0.6593
& 112.1 & 0.5201 & 0.0215 & 0.1728 \\

\quad\quad $-x_6$: Conflicting-value rate
& 0.7939 & 0.7844 & 0.7224 & 0.6628
& 113.3 & 0.5213 & 0.0206 & 0.1723 \\

\quad\quad Three base features only
& 0.7647 & 0.7511 & 0.6843 & 0.5842
& 127.0 & 0.4621 & 0.0246 & 0.1854 \\

\quad\quad Three compact-16 features only
& 0.7659 & 0.7651 & 0.7156 & 0.6359
& 159.8 & 0.4468 & 0.0214 & 0.1797 \\

\addlinespace[2pt]
\multicolumn{9}{@{}l}{\quad\textit{Supervision target}} \\
\quad\quad Absolute quality $Q$
& 0.7925 & 0.7823 & 0.7170 & 0.6518
& 113.5 & 0.5186 & 0.0240 & 0.1730 \\

\quad\quad Brier-style score $1-(C-y)^2$
& 0.7904 & 0.7803 & 0.7079 & 0.6328
& 108.1 & 0.5181 & 0.0234 & 0.1738 \\

\quad\quad Pairwise ranking
& 0.7944 & 0.7825 & 0.7307 & 0.6809
& 114.8 & 0.5212 & 0.0221 & 0.1720 \\

\quad\quad Is-best indicator
& 0.7780 & 0.7676 & 0.6992 & 0.6219
& 124.1 & 0.4871 & 0.0236 & 0.1797 \\

\quad\quad Correctness indicator
& 0.7621 & 0.6810 & 0.7278 & 0.6956
& 96.4 & 0.4737 & 0.0238 & 0.1898 \\

\addlinespace[2pt]
\multicolumn{9}{@{}l}{\quad\textit{Calibration}} \\
\quad\quad Stage-one Platt scaling removed
& 0.7610 & 0.6912 & 0.7214 & 0.6891
& 90.7 & 0.4746 & 0.0216 & 0.1908 \\

\quad\quad Stage-two isotonic calibration removed
& 0.7908 & 0.7878 & 0.7198 & 0.6593
& 112.5 & 0.5162 & 0.1020 & 0.1866 \\

\addlinespace[3pt]


\multicolumn{9}{@{}l}{\textbf{Protocol~B}} \\

\multicolumn{9}{@{}l}{\quad\textit{Reference}} \\
\quad\quad EfficientEval (full system)
& 0.8226 & 0.8352 & 0.7415 & 0.7089
& 106.1 & 0.5766 & 0.0388 & 0.1685 \\

\addlinespace[2pt]
\multicolumn{9}{@{}l}{\quad\textit{Routing rule}} \\
\quad\quad Cost term removed ($\beta=0$)
& 0.8090 & 0.8301 & 0.7480 & 0.7092
& 142.7 & 0.5299 & 0.0580 & 0.1739 \\

\quad\quad Random routing, refitted
& 0.6623 & 0.6817 & 0.6030 & 0.4065
& 101.6 & 0.2916 & 0.1239 & 0.2410 \\

\quad\quad Random routing at serving time
& 0.6565 & 0.6783 & 0.6092 & 0.5232
& 100.7 & 0.2814 & 0.1235 & 0.2471 \\

\addlinespace[2pt]
\multicolumn{9}{@{}l}{\quad\textit{Verifier pool}} \\
\quad\quad FactCC removed; head refitted
& 0.8042 & 0.8224 & 0.7410 & 0.7044
& 143.5 & 0.5210 & 0.0620 & 0.1776 \\

\quad\quad Lettuce-v2 removed; head refitted
& 0.8000 & 0.8264 & 0.7340 & 0.6798
& 158.9 & 0.5046 & 0.0507 & 0.1789 \\

\quad\quad Granite-Guardian-3.1-2B removed; head refitted
& 0.6583 & 0.6758 & 0.6131 & 0.4321
& 75.9 & 0.2926 & 0.1202 & 0.2416 \\

\quad\quad FactCC masked at serving time
& 0.7688 & 0.7803 & 0.7418 & 0.6936
& 117.1 & 0.4746 & 0.0996 & 0.1911 \\

\quad\quad Lettuce-v2 masked at serving time
& 0.7365 & 0.7795 & 0.6576 & 0.6575
& 100.7 & 0.4254 & 0.0969 & 0.1986 \\

\quad\quad Granite-Guardian-3.1-2B masked at serving time
& 0.6463 & 0.6684 & 0.6173 & 0.4913
& 77.1 & 0.2700 & 0.1380 & 0.2501 \\

\quad\quad Cheap features only; no verifier called
& 0.7967 & 0.8147 & 0.7058 & 0.7246
& 27.3 & 0.5771 & 0.0408 & 0.1813 \\

\addlinespace[2pt]
\multicolumn{9}{@{}l}{\quad\textit{Routing features}} \\
\quad\quad $-x_1$: Structured-line ratio
& 0.7923 & 0.8129 & 0.7227 & 0.6762
& 134.5 & 0.5060 & 0.0617 & 0.1836 \\

\quad\quad $-x_2$: BM25 top-3 mean
& 0.8077 & 0.8272 & 0.7466 & 0.7117
& 139.6 & 0.5294 & 0.0563 & 0.1740 \\

\quad\quad $-x_3$: Entity coverage
& 0.8220 & 0.8347 & 0.7415 & 0.7097
& 107.0 & 0.5752 & 0.0397 & 0.1691 \\

\quad\quad $-x_4$: Entity--value colocation
& 0.8217 & 0.8352 & 0.7423 & 0.7034
& 105.3 & 0.5758 & 0.0393 & 0.1692 \\

\quad\quad $-x_5$: Year count
& 0.8236 & 0.8371 & 0.7466 & 0.7122
& 106.7 & 0.5781 & 0.0379 & 0.1679 \\

\quad\quad $-x_6$: Conflicting-value rate
& 0.8225 & 0.8350 & 0.7448 & 0.7151
& 106.3 & 0.5763 & 0.0381 & 0.1683 \\

\quad\quad Three base features only
& 0.7856 & 0.8090 & 0.7231 & 0.6726
& 134.3 & 0.4945 & 0.0626 & 0.1859 \\

\quad\quad Three compact-16 features only
& 0.7962 & 0.8089 & 0.7431 & 0.7299
& 134.5 & 0.5127 & 0.0571 & 0.1784 \\

\addlinespace[2pt]
\multicolumn{9}{@{}l}{\quad\textit{Supervision target}} \\
\quad\quad Absolute quality $Q$
& 0.8143 & 0.8289 & 0.7332 & 0.6770
& 111.0 & 0.5589 & 0.0429 & 0.1723 \\

\quad\quad Brier-style score $1-(C-y)^2$
& 0.8179 & 0.8311 & 0.7364 & 0.6774
& 109.4 & 0.5662 & 0.0461 & 0.1705 \\

\quad\quad Pairwise ranking
& 0.8116 & 0.8236 & 0.7300 & 0.7505
& 101.2 & 0.5601 & 0.0404 & 0.1737 \\

\quad\quad Is-best indicator
& 0.7879 & 0.8120 & 0.7344 & 0.6873
& 130.1 & 0.5009 & 0.0552 & 0.1806 \\

\quad\quad Correctness indicator
& 0.7656 & 0.7333 & 0.7219 & 0.7442
& 76.1 & 0.4907 & 0.0710 & 0.1978 \\

\addlinespace[2pt]
\multicolumn{9}{@{}l}{\quad\textit{Calibration}} \\
\quad\quad Stage-one Platt scaling removed
& 0.7789 & 0.7567 & 0.7191 & 0.7407
& 72.9 & 0.5171 & 0.0530 & 0.1917 \\

\quad\quad Stage-two isotonic calibration removed
& 0.8261 & 0.8562 & 0.7383 & 0.7155
& 106.1 & 0.5829 & 0.1139 & 0.1854 \\

\bottomrule
\end{tabular*}
\end{table*}

\subsection{Where Does the Routing Gain Come From?}
\label{sec:gain-decomp}

\begin{table*}[t]
\centering
\small
\setlength{\tabcolsep}{3.5pt}
\renewcommand{\arraystretch}{1.05}
\caption{Ablation of the routing decision. We replace the learned routing
head with random routing and oracle verifier selection while holding the
verifier pool, input features, training procedure, and calibration fixed.
Random routing preserves the verifier call proportions of the full system.
Oracle selection uses the true best verifier for each instance and therefore
represents an unattainable upper bound.}
\label{tab:abl-decision}
\resizebox{\textwidth}{!}{%
\begin{tabular}{@{}lrrrrrrrrrrrr@{}}
\toprule
& \multicolumn{6}{c}{Protocol A}
& \multicolumn{6}{c}{Protocol B} \\
\cmidrule(lr){2-7}
\cmidrule(lr){8-13}
Variant
& AUROC & AUPRC & BAcc & F1 & ms & HV
& AUROC & AUPRC & BAcc & F1 & ms & HV \\
\midrule
EfficientEval (full system)
& 0.7933 & 0.7838 & 0.7195 & 0.6586 & 112.5 & 0.5206
& 0.8226 & 0.8352 & 0.7415 & 0.7089 & 106.1 & 0.5766 \\

Random routing (matched call shares)
& 0.6322 & 0.5883 & 0.5960 & 0.4930 & 119.0 & 0.2330
& 0.6607 & 0.6835 & 0.6125 & 0.5295 & 102.9 & 0.2884 \\

Oracle verifier selection
& 0.9907 & 0.9854 & 0.9658 & 0.9581 & 148.7 & 0.8355
& 0.9914 & 0.9886 & 0.9698 & 0.9724 & 117.5 & 0.8672 \\
\bottomrule
\end{tabular}%
}
\end{table*}

\begin{table*}[t]
\centering
\small
\setlength{\tabcolsep}{3.5pt}
\renewcommand{\arraystretch}{1.05}
\caption{Verifier-pool ablation results. We remove each pool member
individually and refit the routing head while holding the remaining
components fixed. The final row uses only the inexpensive input features
and does not invoke any verifier.}
\label{tab:abl-pool}
\resizebox{\textwidth}{!}{%
\begin{tabular}{@{}lrrrrrrrrrrrr@{}}
\toprule
& \multicolumn{6}{c}{Protocol A}
& \multicolumn{6}{c}{Protocol B} \\
\cmidrule(lr){2-7}
\cmidrule(lr){8-13}
Variant
& AUROC & AUPRC & BAcc & F1 & ms & HV
& AUROC & AUPRC & BAcc & F1 & ms & HV \\
\midrule
EfficientEval (full system)
& 0.7933 & 0.7838 & 0.7195 & 0.6586 & 112.5 & 0.5206
& 0.8226 & 0.8352 & 0.7415 & 0.7089 & 106.1 & 0.5766 \\

w/o FactCC (refitted)
& 0.7549 & 0.7460 & 0.6939 & 0.6007 & 189.6 & 0.4131
& 0.8042 & 0.8224 & 0.7410 & 0.7044 & 143.5 & 0.5210 \\

w/o Lettuce-v2 (refitted)
& 0.7430 & 0.7325 & 0.6690 & 0.5430 & 189.6 & 0.3938
& 0.8000 & 0.8264 & 0.7340 & 0.6798 & 158.9 & 0.5046 \\

w/o Granite-Guardian-3.1-2B (refitted)
& 0.6944 & 0.6588 & 0.6354 & 0.5090 & 88.9 & 0.3542
& 0.6583 & 0.6758 & 0.6131 & 0.4321 & 75.9 & 0.2926 \\

No verifier (cheap features only)
& 0.7493 & 0.7311 & 0.6646 & 0.5356 & 33.4 & 0.4819
& 0.7967 & 0.8147 & 0.7058 & 0.7246 & 27.3 & 0.5771 \\
\bottomrule
\end{tabular}%
}
\end{table*}

\begin{table*}[t]
\centering
\small
\setlength{\tabcolsep}{3.5pt}
\renewcommand{\arraystretch}{1.05}
\caption{Leave-one-feature-out ablation results. Each of the six
inexpensive pre-call features is removed individually, and the routing
head is refitted using the remaining five features.}
\label{tab:abl-feat}
\resizebox{\textwidth}{!}{%
\begin{tabular}{@{}lrrrrrrrrrrrr@{}}
\toprule
& \multicolumn{6}{c}{Protocol A}
& \multicolumn{6}{c}{Protocol B} \\
\cmidrule(lr){2-7}
\cmidrule(lr){8-13}
Variant
& AUROC & AUPRC & BAcc & F1 & ms & HV
& AUROC & AUPRC & BAcc & F1 & ms & HV \\
\midrule
EfficientEval (full system)
& 0.7933 & 0.7838 & 0.7195 & 0.6586 & 112.5 & 0.5206
& 0.8226 & 0.8352 & 0.7415 & 0.7089 & 106.1 & 0.5766 \\

$-x_1$: Structured-line ratio
& 0.7794 & 0.7650 & 0.7008 & 0.6296 & 120.0 & 0.4918
& 0.7923 & 0.8129 & 0.7227 & 0.6762 & 134.5 & 0.5060 \\

$-x_2$: BM25 top-3 mean
& 0.7671 & 0.7635 & 0.7118 & 0.6311 & 160.4 & 0.4486
& 0.8077 & 0.8272 & 0.7466 & 0.7117 & 139.6 & 0.5294 \\

$-x_3$: Entity coverage
& 0.7881 & 0.7781 & 0.7165 & 0.6534 & 110.4 & 0.5125
& 0.8220 & 0.8347 & 0.7415 & 0.7097 & 107.0 & 0.5752 \\

$-x_4$: Entity--value colocation
& 0.7922 & 0.7829 & 0.7219 & 0.6624 & 114.6 & 0.5173
& 0.8217 & 0.8352 & 0.7423 & 0.7034 & 105.3 & 0.5758 \\

$-x_5$: Year count
& 0.7929 & 0.7834 & 0.7200 & 0.6593 & 112.1 & 0.5201
& 0.8236 & 0.8371 & 0.7466 & 0.7122 & 106.7 & 0.5781 \\

$-x_6$: Conflicting-value rate
& 0.7939 & 0.7844 & 0.7224 & 0.6628 & 113.3 & 0.5213
& 0.8225 & 0.8350 & 0.7448 & 0.7151 & 106.3 & 0.5763 \\
\bottomrule
\end{tabular}%
}
\end{table*}

Table~\ref{tab:abl-decision} shows that the gain depends strongly on
instance-level verifier assignment. Replacing the learned router with random
routing while preserving its verifier call shares reduces AUROC from
$0.7933$ to $0.6322$ under Protocol~A and from $0.8226$ to $0.6607$
under Protocol~B. In contrast, oracle verifier selection reaches about
$0.99$ AUROC under both protocols, indicating substantial complementarity
within the verifier pool.

Table~\ref{tab:abl-pool} further shows that all three pool members
contribute to the final system. Removing FactCC, Lettuce-v2, or
Granite-Guardian-3.1-2B lowers Protocol~B AUROC to $0.8042$, $0.8000$,
and $0.6583$, respectively. The cheap-feature-only control reaches
$0.7967$ AUROC at $27.3$\,ms, showing that the routing features themselves
carry useful factuality signal, while routed verification provides additional
quality.

Finally, Table~\ref{tab:abl-feat} identifies the structured-line ratio
and BM25 top-3 mean as the strongest individual routing features. Removing
either causes the largest AUROC drop and increases latency under both
protocols. The remaining features have smaller individual effects, suggesting
that they contribute mainly through complementary or interaction effects.

\subsection{\texorpdfstring{Why a Relative-Quality Target?}{Why a Relative-Quality Target?}}
\label{sec:target-ablation}

\begin{table*}[t]
\centering
\small
\setlength{\tabcolsep}{3.5pt}
\renewcommand{\arraystretch}{1.05}
\caption{Routing-target ablation results. We train the routing head using
six alternative supervision signals while holding the verifier pool,
input features, training procedure, and calibration fixed.}
\label{tab:abl-target}
\resizebox{\textwidth}{!}{%
\begin{tabular}{@{}lrrrrrrrrrrrr@{}}
\toprule
& \multicolumn{6}{c}{Protocol A}
& \multicolumn{6}{c}{Protocol B} \\
\cmidrule(lr){2-7}
\cmidrule(lr){8-13}
Routing target
& AUROC & AUPRC & BAcc & F1 & ms & HV
& AUROC & AUPRC & BAcc & F1 & ms & HV \\
\midrule
Relative quality $T$ (ours)
& 0.7933 & 0.7838 & 0.7195 & 0.6586 & 112.5 & 0.5206
& 0.8226 & 0.8352 & 0.7415 & 0.7089 & 106.1 & 0.5766 \\

Absolute quality $Q$
& 0.7925 & 0.7823 & 0.7170 & 0.6518 & 113.5 & 0.5186
& 0.8143 & 0.8289 & 0.7332 & 0.6770 & 111.0 & 0.5589 \\

Brier-style score $1-(C-y)^2$
& 0.7904 & 0.7803 & 0.7079 & 0.6328 & 108.1 & 0.5181
& 0.8179 & 0.8311 & 0.7364 & 0.6774 & 109.4 & 0.5662 \\

Pairwise ranking
& 0.7944 & 0.7825 & 0.7307 & 0.6809 & 114.8 & 0.5212
& 0.8116 & 0.8236 & 0.7300 & 0.7505 & 101.2 & 0.5601 \\

Is-best indicator
& 0.7780 & 0.7676 & 0.6992 & 0.6219 & 124.1 & 0.4871
& 0.7879 & 0.8120 & 0.7344 & 0.6873 & 130.1 & 0.5009 \\

Correctness indicator
& 0.7621 & 0.6810 & 0.7278 & 0.6956 & 96.4 & 0.4737
& 0.7656 & 0.7333 & 0.7219 & 0.7442 & 76.1 & 0.4907 \\
\bottomrule
\end{tabular}%
}
\end{table*}

Table~\ref{tab:abl-target} compares six supervision targets while holding
the verifier pool, features, learner, cost term, and calibration fixed.
Under Protocol~B, the relative-quality target achieves the highest AUROC
($0.8226$), outperforming absolute quality ($0.8143$), Brier-style
supervision ($0.8179$), pairwise ranking ($0.8116$), and the two binary
targets. The largest degradations occur for the is-best and correctness
indicators, which fall to $0.7879$ and $0.7656$, respectively.

Protocol~A shows smaller differences among targets that distinguish degrees of verifier quality, with pairwise ranking slightly exceeding relative quality in AUROC ($0.7944$ vs. $0.7933$). Overall, the results favor these targets over binary winner or correctness labels, while relative quality provides the strongest official-split Protocol~B operating point.

\subsection{Why Decide Before Paying?}
\label{sec:cascades}

\begin{table*}[t]
\centering
\small
\setlength{\tabcolsep}{3.2pt}
\renewcommand{\arraystretch}{1.05}
\caption{Comparison with adaptive multi-call alternatives. EfficientEval
selects one verifier before inference, whereas the cascade and second-call
baselines may invoke additional verifiers. Calls denotes the mean number
of verifier calls per summary. For each alternative, we report its
strongest-performing decision rule.}
\label{tab:abl-cascade}
\resizebox{\textwidth}{!}{%
\begin{tabular}{@{}lrrrrrrrrrrrrrr@{}}
\toprule
& \multicolumn{7}{c}{Protocol A}
& \multicolumn{7}{c}{Protocol B} \\
\cmidrule(lr){2-8}
\cmidrule(lr){9-15}
Variant
& AUROC & AUPRC & BAcc & F1 & ms & HV & Calls
& AUROC & AUPRC & BAcc & F1 & ms & HV & Calls \\
\midrule
EfficientEval (pre-call; one verifier)
& 0.7933 & 0.7838 & 0.7195 & 0.6586 & 112.5 & 0.5206 & 1.00
& 0.8226 & 0.8352 & 0.7415 & 0.7089 & 106.1 & 0.5766 & 1.00 \\

Cascade (learned deferral)
& 0.7106 & 0.7237 & 0.6885 & 0.5738 & 160.2 & 0.3537 & 1.56
& 0.7767 & 0.8125 & 0.7415 & 0.6842 & 161.8 & 0.4639 & 1.78 \\

Second call (small head margin)
& 0.7949 & 0.7813 & 0.7136 & 0.6520 & 143.4 & 0.5053 & 1.19
& 0.8285 & 0.8403 & 0.7390 & 0.7054 & 125.9 & 0.5742 & 1.16 \\
\bottomrule
\end{tabular}%
}
\end{table*}

Table~\ref{tab:abl-cascade} compares pre-call routing with adaptive strategies that
make additional verifier calls. The learned-deferral cascade is both slower
and less accurate than \ours{} under both protocols. A second-call strategy
based on a small routing-head margin slightly increases AUROC, from $0.7933$
to $0.7949$ under Protocol~A and from $0.8226$ to $0.8285$ under
Protocol~B, but requires $1.19$ and $1.16$ verifier calls per summary and
raises latency to $143.4$ and $125.9$\,ms, respectively.

Thus, additional verification can recover a small amount of quality, but at
additional computational cost. By deciding before any verifier is executed,
\ours{} maintains exactly one verifier call and achieves the highest HV among
the compared strategies under both protocols.

The second-call policy extends \ours{} by conditionally invoking
a second verifier after the initial call. Under Protocol~B, the small-margin
variant gained $0.0059$ AUROC at an additional $19.8$\,ms per summary and made a
second call on approximately $16\%$ of summaries. A strict one-call policy is
useful when the workload requires exactly one verifier invocation per summary.
The optional second call offers a higher-AUROC operating point when the
workload can accommodate the additional latency.

\twocolumn[{%
\begin{minipage}{\textwidth}
\captionsetup{hypcap=false}
\subsection{\texorpdfstring{Comparison with Learned Routing Representations}{Comparison with Learned Routing Representations}}
\label{sec:learned-routing-representations}

\par\medskip
\begingroup
\centering
\small
\setlength{\tabcolsep}{4pt}
\captionof{table}{Routing by input representation under Protocol~B. Pooled AUROC
is reported as mean $\pm$ standard deviation over ten seeds. The change in
AUROC is relative to the six-feature router, with Bonferroni-adjusted
intervals from 2,000 paired source-document bootstrap draws over four
comparisons. Total latency includes representation computation. The last
three columns report the proportion of inputs sent to each pool verifier.
Granite denotes Granite-3.1-2B. PCs are principal components.}
\label{tab:embedding-routing}
\begin{tabular}{@{}lrrrrrrr@{}}
\toprule
& & & & \multicolumn{1}{c}{Total} & \multicolumn{3}{c}{Verifier calls (\%)} \\
\cmidrule(lr){6-8}
Representation & Dim. & AUROC & $\Delta$ AUROC [adj. CI] & ms & FactCC & Lettuce-v2 & Granite \\
\midrule
Six features & 6 & $0.823 \pm 0.005$ & -- & 106 & 34.3 & 34.7 & 30.9 \\
Embedding (32 PCs) & 32 & $0.795 \pm 0.005$ & $-0.028$ $[-0.047, -0.008]$ & 148 & 0.6 & 21.2 & 78.2 \\
Six features + 32 PCs & 38 & $0.809 \pm 0.006$ & $-0.014$ $[-0.021, -0.006]$ & 144 & 28.2 & 34.2 & 37.6 \\
Embedding (no PCA) & 1,152 & $0.793 \pm 0.004$ & $-0.030$ $[-0.051, -0.007]$ & 163 & 0.1 & 5.6 & 94.3 \\
Embedding (6 PCs) & 6 & $0.784 \pm 0.007$ & $-0.038$ $[-0.057, -0.019]$ & 144 & 0.7 & 25.4 & 73.9 \\
\bottomrule
\end{tabular}
\par\endgroup

\par\medskip
\begingroup
\centering
\small
\setlength{\tabcolsep}{5pt}
\captionof{table}{Mean AUROC over ten seeds by FRANK error type under Protocol~B.
Each column compares the same 257 supported summaries with the unsupported
summaries annotated with that error type. An unsupported summary can have
multiple error types. Content verifiability groups out-of-article and
grammatical errors. Bold marks the highest AUROC in each column.}
\label{tab:frank-error-types}
\begin{tabular}{@{}lrrrrr@{}}
\toprule
System & Entity & Predicate & Circumstance & Discourse & Content verifiability \\
\midrule
Unsupported summaries & 307 & 90 & 100 & 103 & 421 \\
\midrule
Six features & 0.8877 & 0.9252 & 0.9088 & 0.7018 & 0.9498 \\
Embedding (32 PCs) & 0.9069 & 0.9437 & 0.9220 & 0.7777 & 0.9579 \\
Six features + 32 PCs & 0.8825 & 0.9115 & 0.9083 & 0.7128 & 0.9461 \\
Embedding (no PCA) & 0.9172 & \textbf{0.9460} & 0.9153 & 0.7954 & 0.9604 \\
Embedding (6 PCs) & 0.8944 & 0.9405 & \textbf{0.9248} & 0.7688 & 0.9542 \\
\midrule
Fixed FactCC & 0.7864 & 0.7836 & 0.7887 & 0.6968 & 0.7798 \\
Fixed Lettuce-v2 & 0.6484 & 0.6253 & 0.7570 & 0.5407 & 0.7422 \\
Fixed Granite-3.1-2B & \textbf{0.9232} & 0.9455 & 0.9167 & \textbf{0.8010} & \textbf{0.9614} \\
\bottomrule
\end{tabular}
\par\endgroup
\par\medskip
\end{minipage}%
}]

Under Protocol~B, we varied the routing representation while
retaining the verifier pool, random-forest heads, supervision target,
cost-weight selection procedure, calibration, and ten seeds.
We used the frozen \texttt{bge-small-en-v1.5} model to encode sources and
summaries separately. Texts were split into consecutive windows of at most
510 content tokens, and each text vector was computed by averaging its
window vectors. The pair representation concatenates the summary vector,
the absolute difference between the two vectors, and their elementwise
product (1,152 dimensions). We tested the full embedding and projections
to 32 or 6 principal components, with standardization and PCA fitted
on the corresponding fit split. We also appended the 32 components to
the six original features. Latency combines recorded verifier and router
costs with representation time. Encoding took $31.9$\,ms per pair on
average when timing one pair at a time on an NVIDIA GB10.

The six-feature router achieved $0.823$ pooled AUROC at
$106$\,ms (Table~\ref{tab:embedding-routing}). The 32-component embedding
achieved $0.795$ at $148$\,ms alone and $0.809$ at $144$\,ms when combined
with the six features. Each of the four embedding variants had lower pooled
AUROC after Bonferroni correction and higher mean latency. The three
embedding-only variants sent $74$--$94\%$ of test inputs to Granite-3.1-2B,
compared with $31\%$ for the six-feature router.

We also grouped FRANK summaries by error type using the original
sentence-level annotations. A summary entered an error group if at least
two annotators marked the same error subtype in at least one sentence.
The table compares each error group with the same supported summaries
(Table~\ref{tab:frank-error-types}).

Relative to the six-feature router, the 32-component embedding
raised AUROC for entity errors by $0.019$ and discourse errors by $0.076$.
Only these two gains had unadjusted paired 95\% bootstrap intervals above
zero for this representation. The embedding sent $89\%$ of FRANK inputs
to Granite-3.1-2B, compared with $57\%$ for the six-feature router. Its
AUROC for both error groups remained below that of fixed Granite-3.1-2B.

\section{Routing Baselines and Cascade Frontiers}
\label{sec:routing-baselines}

\subsection{Adaptive Detection Routing Baseline}
\label{sec:adr}

We implement a task-adapted version of HalluScan's ADR using the same three-verifier pool as \ours{}. ADR predicts a
single verifier-independent unsupported-content risk from inexpensive input
features and uses two thresholds to route examples among verifier tiers
ordered by training-set AUROC. The risk model is a histogram
gradient-boosted classifier, and the routing thresholds are selected using
source-grouped out-of-fold predictions on the training partition by
exhaustively searching threshold pairs on a 0.01 grid; ties are resolved by
lower latency. ADR-v1 denotes our no-latency-budget experimental variant, invokes
exactly one verifier per summary, and is not a version identifier used
in HalluScan. No test labels or test evaluation results
are used for model or threshold selection. Reported latency includes feature
extraction, risk prediction, routing, and the selected verifier call.

The risk features are summary dependency depth, named-entity count, source
and summary word counts, and number-like-token count; the classifier uses
100 boosting iterations, learning rate 0.03, maximum depth 3, and minimum
leaf size 20.

\subsection{\texorpdfstring{Additional Pre-Call Routing Baselines}{Additional Pre-Call Routing Baselines}}
\label{sec:adapted-precall-baselines}

All four adaptations use the same verifier pool, six input
features, split assignments, and ten evaluation seeds as \ours{}.
They share per-verifier Platt calibration, post-routing isotonic
calibration, and the validation threshold criterion. Latency includes
feature extraction, router inference and selection, calibration, and the
selected verifier call. For each router we searched 16 hyperparameter
configurations over five training-only splits, using its own validation
criterion. Each router retains its own cost-parameter grid. We use the
same operating-point rule across routers, choosing the cheapest
setting within $0.005$ of its best validation AUROC.

\paragraph{IRT-Router.}
We use the multidimensional item-response model
\cite{song-etal-2025-irt}. The six features parameterize input difficulty
and discrimination, and a learned vector represents each verifier's
ability. The selection rule balances predicted correctness against
normalized mean training latency.

\paragraph{MixLLM.}
We use the offline component of MixLLM
\cite{wang-etal-2025-mixllm}. Separate regressors predict each verifier's
quality and per-example latency. The selection score trades off
these two predictions and retains the uncertainty term.

\paragraph{Query Routing for Homogeneous Tools.}
Following \citet{mu-etal-2024-query}, an MLP predicts a quality
score for each verifier. The cost-saving rule assigns one verifier to
each example while minimizing total mean training latency under a
minimum average predicted-quality constraint. Assignments are optimized
jointly over the input batch before any verifier runs. The constraint is
chosen on validation data and applied to the evaluation inputs without
their labels.

\paragraph{Zooter.}
We train a router to match a softmax distribution of calibrated
verifier quality scores using the distillation approach of
\citet{lu-etal-2024-routing}. The adapted router subtracts a
tunable latency penalty from its predicted probabilities before
selecting the verifier.

For the budget comparison, each baseline selects the setting with
highest validation AUROC under EfficientEval's validation latency
budget. Table~\ref{tab:adapted-precall-budget} reports the resulting
test operating points and the paired AUROC differences.

\begin{table*}[!t]
\centering
\small
\setlength{\tabcolsep}{5pt}
\caption{Additional pre-call baselines with a validation latency
budget. Budget AUROC and ms are measured on the evaluation split for the
configuration selected under EfficientEval's validation latency budget.
$\Delta$ is EfficientEval's AUROC minus the baseline's at the main
(Table~\ref{tab:main}) or budget-constrained operating point. Intervals
use 2,000 paired source-document bootstrap replicates, with Bonferroni
adjustment over eight comparisons per protocol.}
\label{tab:adapted-precall-budget}
\begin{tabular}{@{}llrrrr@{}}
\toprule
Protocol & Router & Budget AUROC & ms & $\Delta$ main [adj. CI] & $\Delta$ budget [adj. CI] \\
\midrule
A & IRT-Router & 0.7408 & 95.1 & $0.0501\;[0.0413, 0.0590]$ & $0.0525\;[0.0431, 0.0624]$ \\
 & MixLLM & 0.7696 & 103.6 & $0.0218\;[0.0157, 0.0279]$ & $0.0237\;[0.0175, 0.0307]$ \\
 & Query Routing & 0.7684 & 112.3 & $0.0208\;[0.0159, 0.0261]$ & $0.0249\;[0.0192, 0.0304]$ \\
 & Zooter & 0.7766 & 108.0 & $0.0097\;[0.0050, 0.0149]$ & $0.0167\;[0.0113, 0.0223]$ \\
\midrule
B & IRT-Router & 0.7473 & 73.5 & $0.0689\;[0.0549, 0.0840]$ & $0.0752\;[0.0577, 0.0936]$ \\
 & MixLLM & 0.7807 & 99.7 & $0.0222\;[0.0115, 0.0336]$ & $0.0419\;[0.0300, 0.0554]$ \\
 & Query Routing & 0.7872 & 96.0 & $0.0339\;[0.0234, 0.0456]$ & $0.0354\;[0.0231, 0.0491]$ \\
 & Zooter & 0.8144 & 101.4 & $0.0098\;[0.0015, 0.0178]$ & $0.0081\;[0.0002, 0.0165]$ \\
\bottomrule
\end{tabular}
\end{table*}
\FloatBarrier


\begin{table*}[p]
\centering
\fontsize{6.5pt}{7.0pt}\selectfont
\setlength{\tabcolsep}{2.0pt}
\renewcommand{\arraystretch}{0.96}

\caption{Comprehensive routing-baseline comparison under both protocols.
We report the complete \ours{} quality--cost sweep, ADR-v1 as an adaptive
pre-call single-verifier baseline, validation-selected post-call rules, and
retrospective best configurations from exhaustive cascade-family sweeps.
The exhaustive cascade sweep is reported only as an optimistic sensitivity
analysis because its configuration is selected on evaluation outputs rather
than validation data.}
\label{tab:routing-baselines}

\begin{tabular*}{\textwidth}{
@{\extracolsep{\fill}}
>{\raggedright\arraybackslash}p{6.4cm}
rrrrrrr
@{}
}
\toprule
System
& AUROC & AUPRC & BAcc & F1 & ms & HV & Calls \\
\midrule


\multicolumn{8}{@{}l}{\textbf{Protocol~A}} \\

\multicolumn{8}{@{}l}{%
\quad\textit{EfficientEval cost--quality sweep}
} \\

\quad\quad $\beta=0.0$
& 0.7574 & 0.7513 & 0.6943 & 0.5971
& 189.1 & 0.4175 & 1.00 \\

\quad\quad $\beta=0.1$ \textbf{(chosen on validation in 57 of 100 splits)} & 0.7954 & 0.7860 & 0.7267 & 0.6700 & 117.1 & 0.5217 & 1.00 \\
\quad\quad $\beta=0.2$ \textbf{(chosen on validation in 43 of 100 splits)} & 0.7896 & 0.7797 & 0.7094 & 0.6369 & 106.7 & 0.5174 & 1.00 \\

\quad\quad $\beta=0.4$
& 0.7328 & 0.7272 & 0.6655 & 0.5150
& 96.9 & 0.4205 & 1.00 \\

\quad\quad $\beta=0.6$
& 0.6033 & 0.6084 & 0.6012 & 0.3423
& 86.5 & 0.1888 & 1.00 \\

\quad\quad $\beta=0.8$
& 0.5483 & 0.5205 & 0.5406 & 0.1712
& 79.0 & 0.0889 & 1.00 \\

\quad\quad $\beta=1.2$
& 0.5405 & 0.4992 & 0.5240 & 0.1208
& 78.5 & 0.0747 & 1.00 \\

\quad\quad $\beta=1.6$
& 0.5328 & 0.4570 & 0.5163 & 0.4642
& 78.1 & 0.0604 & 1.00 \\

\quad\quad $\beta=2.4$
& 0.5324 & 0.4533 & 0.5161 & 0.4774
& 78.1 & 0.0597 & 1.00 \\

\quad\quad $\beta=3.2$
& 0.5324 & 0.4533 & 0.5161 & 0.4774
& 78.1 & 0.0597 & 1.00 \\

\addlinespace[1.5pt]
\multicolumn{8}{@{}l}{%
\quad\textit{Selected pre-call and post-call baselines}
} \\

\quad\quad EfficientEval (pre-call routing; full timing)
& 0.7933 & 0.7838 & 0.7195 & 0.6586
& 112.5 & 0.5206 & 1.00 \\

\quad\quad Cascade: low-confidence escalation
& 0.7017 & 0.6837 & 0.6335 & 0.4578
& 158.2 & 0.3396 & 1.58 \\

\quad\quad Cascade: disagreement escalation
& 0.5910 & 0.5862 & 0.5861 & 0.3227
& 200.9 & 0.1454 & 2.19 \\

\quad\quad Cascade: learned deferral
& 0.7106 & 0.7237 & 0.6885 & 0.5738
& 160.2 & 0.3537 & 1.56 \\

\quad\quad Second call: small head margin
& 0.7949 & 0.7813 & 0.7136 & 0.6520
& 143.4 & 0.5053 & 1.19 \\

\quad\quad Second call: small discounted margin
& 0.7976 & 0.7860 & 0.7204 & 0.6589
& 140.3 & 0.5116 & 1.15 \\

\quad\quad Second call: verifier uncertainty
& 0.7917 & 0.7835 & 0.7219 & 0.6625
& 125.2 & 0.5104 & 1.07 \\

\quad\quad ADR-v1 (HalluScan-style; one verifier)
& 0.7674 & 0.6925 & 0.7089 & 0.6423 & 129.0 & 0.4658 & 1.00 \\

\addlinespace[1.5pt]
\multicolumn{8}{@{}l}{%
\quad\textit{Exhaustive cascade sweep: best configuration per family}
} \\

\quad\quad Cascade family: confidence trigger
& 0.7581 & 0.7141 & 0.7069 & 0.6425
& 234.6 & 0.3951 & 1.81 \\

\multicolumn{8}{@{\hspace{2.2em}}p{\dimexpr\textwidth-2.2em\relax}@{}}{%
\itshape
Lettuce-v2 first; escalate to the strongest remaining verifier when its
signal falls below the 80\% quantile.
} \\

\quad\quad Cascade family: learned-error trigger
& 0.7790 & 0.7628 & 0.6940 & 0.6160
& 244.4 & 0.4216 & 1.60 \\

\multicolumn{8}{@{\hspace{2.2em}}p{\dimexpr\textwidth-2.2em\relax}@{}}{%
\itshape
Granite-Guardian-3.1-2B first; escalate to the strongest remaining
verifier when its signal falls below the 60\% quantile.
} \\

\quad\quad Cascade family: learned error $+$ cheap score
& 0.7873 & 0.7769 & 0.7062 & 0.6184
& 242.3 & 0.4353 & 1.55 \\

\multicolumn{8}{@{\hspace{2.2em}}p{\dimexpr\textwidth-2.2em\relax}@{}}{%
\itshape
Granite-Guardian-3.1-2B first; escalate to the strongest remaining
verifier when its signal falls below the 55\% quantile.
} \\


\addlinespace[3pt]
\multicolumn{8}{@{}l}{\textbf{Protocol~B}} \\

\multicolumn{8}{@{}l}{%
\quad\textit{EfficientEval cost--quality sweep}
} \\

\quad\quad $\beta=0.0$
& 0.8090 & 0.8301 & 0.7480 & 0.7092
& 142.7 & 0.5299 & 1.00 \\

\quad\quad $\beta=0.1$ \textbf{(chosen on validation in 10 of 10 splits)} & 0.8226 & 0.8352 & 0.7415 & 0.7089 & 106.1 & 0.5766 & 1.00 \\

\quad\quad $\beta=0.2$
& 0.8030 & 0.8164 & 0.7217 & 0.6593
& 98.3 & 0.5464 & 1.00 \\

\quad\quad $\beta=0.4$
& 0.7708 & 0.7888 & 0.6921 & 0.5785
& 91.4 & 0.4922 & 1.00 \\

\quad\quad $\beta=0.6$
& 0.5716 & 0.6332 & 0.6018 & 0.3465
& 69.3 & 0.1333 & 1.00 \\

\quad\quad $\beta=0.8$
& 0.5742 & 0.6297 & 0.5908 & 0.3118
& 67.6 & 0.1384 & 1.00 \\

\quad\quad $\beta=1.2$
& 0.5730 & 0.6122 & 0.5525 & 0.1917
& 66.1 & 0.1363 & 1.00 \\

\quad\quad $\beta=1.6$
& 0.5702 & 0.5877 & 0.5280 & 0.2011
& 65.3 & 0.1312 & 1.00 \\

\quad\quad $\beta=2.4$
& 0.5709 & 0.5686 & 0.5339 & 0.4534
& 64.9 & 0.1326 & 1.00 \\

\quad\quad $\beta=3.2$
& 0.5709 & 0.5686 & 0.5339 & 0.4534
& 64.9 & 0.1326 & 1.00 \\

\addlinespace[1.5pt]
\multicolumn{8}{@{}l}{%
\quad\textit{Selected pre-call and post-call baselines}
} \\

\quad\quad EfficientEval (pre-call routing; full timing)
& 0.8226 & 0.8352 & 0.7415 & 0.7089
& 106.1 & 0.5766 & 1.00 \\

\quad\quad Cascade: low-confidence escalation
& 0.7519 & 0.7714 & 0.6729 & 0.5435
& 119.7 & 0.4435 & 1.53 \\

\quad\quad Cascade: disagreement escalation
& 0.6203 & 0.6474 & 0.6102 & 0.4004
& 153.9 & 0.2035 & 2.19 \\

\quad\quad Cascade: learned deferral
& 0.7767 & 0.8125 & 0.7415 & 0.6842
& 161.8 & 0.4639 & 1.78 \\

\quad\quad Second call: small head margin
& 0.8285 & 0.8403 & 0.7390 & 0.7054
& 125.9 & 0.5742 & 1.16 \\

\quad\quad Second call: small discounted margin
& 0.8224 & 0.8364 & 0.7497 & 0.7307
& 120.6 & 0.5671 & 1.12 \\

\quad\quad Second call: verifier uncertainty
& 0.8174 & 0.8331 & 0.7414 & 0.7170
& 128.4 & 0.5533 & 1.20 \\

\quad\quad ADR-v1 (HalluScan-style; one verifier)
& 0.7968 & 0.8040 & 0.7342 & 0.7080 & 124.9 & 0.5196 & 1.00 \\

\addlinespace[1.5pt]
\multicolumn{8}{@{}l}{%
\quad\textit{Exhaustive cascade sweep: best configuration per family}
} \\

\quad\quad Cascade family: confidence trigger
& 0.8058 & 0.8261 & 0.7417 & 0.7099
& 165.7 & 0.5102 & 1.89 \\

\multicolumn{8}{@{\hspace{2.2em}}p{\dimexpr\textwidth-2.2em\relax}@{}}{%
\itshape
FactCC first; escalate to the strongest remaining verifier when its
signal falls below the 95\% quantile.
} \\

\quad\quad Cascade family: learned-error trigger
& 0.8028 & 0.8194 & 0.7139 & 0.6594
& 166.6 & 0.5048 & 1.20 \\

\multicolumn{8}{@{\hspace{2.2em}}p{\dimexpr\textwidth-2.2em\relax}@{}}{%
\itshape
Granite-Guardian-3.1-2B first; escalate to FactCC when its signal falls
below the 15\% quantile.
} \\

\quad\quad Cascade family: learned error $+$ cheap score
& 0.8124 & 0.8267 & 0.7299 & 0.6809
& 169.7 & 0.5188 & 1.30 \\

\multicolumn{8}{@{\hspace{2.2em}}p{\dimexpr\textwidth-2.2em\relax}@{}}{%
\itshape
Granite-Guardian-3.1-2B first; escalate to FactCC when its signal falls
below the 20\% quantile.
} \\

\bottomrule
\end{tabular*}
\end{table*}

\subsection{Quality--Cost and Cascade Comparisons}

Table~\ref{tab:routing-baselines} reports the complete quality--cost sweep for
\ours{} together with the adaptive pre-call ADR-v1 baseline and post-call routing and cascade baselines. Varying
$\beta$ traces the trade-off available within the one-call policy class:
larger values increasingly favor inexpensive verifiers, reducing latency at
the cost of predictive quality. Under Protocol~A, validation selects $\beta=0.1$ in 57 of the
100 fit/validation splits and $\beta=0.2$ in the remaining 43;
under Protocol~B, it selects $\beta=0.1$ in all ten runs.
These selected operating points lie near the highest-AUROC region
of the corresponding sweeps.

The post-call comparisons show a different trade-off. Standard confidence,
disagreement, and learned-deferral cascades make substantially more verifier
calls without improving on the pre-call router. Second-call policies are more
competitive: under Protocol~B, the small-margin rule increases AUROC from
$0.8226$ to $0.8285$, but raises latency from $106.1$ to $125.9$\,ms and
uses $1.16$ calls per summary. A similar pattern holds under Protocol~A.
Thus, additional calls can recover modest quality gains, whereas \ours{}
targets a lower-cost operating point by committing to exactly one verifier
before inference.

Finally, we report a retrospective exhaustive sweep over cascade
configurations to test whether the weaker cascade results are attributable
to a particular hand-chosen configuration. Because validation scores were
not retained for this sweep, the best configuration in each family is
selected on the evaluation outputs and should therefore be interpreted as
an optimistic sensitivity analysis rather than a deployable baseline.
Even under this favorable selection, the resulting cascades remain slower
than \ours{} while achieving lower AUROC under both protocols.

\par\medskip
\noindent\begin{minipage}{\columnwidth}
\captionsetup{hypcap=false}
\centering
\scriptsize
\setlength{\tabcolsep}{3pt}
\captionof{table}{Latency needed to reach a target AUROC: \ours{}
versus cascades. Each row fixes a target AUROC. Each cell gives the lowest
mean latency, in milliseconds per summary, among all configurations of that
method whose AUROC is at least the target; a dash (--) means that no
configuration reaches the target. A cascade first calls one verifier and
calls a second verifier when its escalation trigger fires: Confidence
escalates when the first verifier's score is uncertain, Learned uses a
learned error predictor, and Learned + score also gives that predictor the
first verifier's score. The sweep covers 540 cascade configurations per
protocol. Latency counts verifier calls and feature extraction. The last two
rows give the highest AUROC each method reaches; a dash appears wherever
this value is below the target.}
\label{tab:cascade-auroc-targets}
\begin{tabular}{@{}llrrrr@{}}
\toprule
& & \multicolumn{4}{c}{Lowest latency to reach the target (ms per summary)} \\
\cmidrule(l){3-6}
& & & \multicolumn{3}{c}{Cascade, by escalation trigger} \\
\cmidrule(l){4-6}
Protocol & \shortstack[l]{Target\\AUROC} & \ours{} & Confidence & Learned & \shortstack[r]{Learned\\+ score} \\
\midrule
A & 0.77 & \textbf{105.4} & -- & 232.1 & 128.2 \\
 & 0.78 & \textbf{105.4} & -- & -- & 236.0 \\
 & 0.79 & \textbf{116.3} & -- & -- & -- \\
\midrule
B & 0.80 & \textbf{98.3} & 157.0 & 164.4 & 162.0 \\
 & 0.81 & \textbf{105.8} & -- & -- & 169.7 \\
 & 0.82 & \textbf{105.8} & -- & -- & -- \\
\midrule
\multicolumn{6}{@{}l}{\textit{Highest AUROC reached in the sweep}} \\
A & & \textbf{0.7952} & 0.7581 & 0.7790 & 0.7873 \\
B & & \textbf{0.8224} & 0.8058 & 0.8028 & 0.8124 \\
\bottomrule
\end{tabular}
\end{minipage}
\par\medskip

To compare one verifier call with cascades at equal quality,
Table~\ref{tab:cascade-auroc-targets} reports, for each target AUROC, the
lowest latency at which each method reaches it. At every target that a
cascade reaches, \ours{} is faster. Under Protocol~B, \ours{} takes $98.3$
and $105.8$\,ms per summary at targets of $0.80$ and $0.81$, while the
fastest cascade takes $157.0$ and $169.7$\,ms. No cascade reaches $0.82$
under Protocol~B or $0.79$ under Protocol~A; the highest cascade AUROC in
the Protocol~B sweep is $0.8124$, compared with $0.8224$ for \ours{}.

\FloatBarrier

\section{End-to-End Re-Execution}
\label{sec:live-execution}

\begin{table}[t]
\centering
\scriptsize
\setlength{\tabcolsep}{1.8pt}
\renewcommand{\arraystretch}{1.06}
\caption{Agreement between online execution and cached-score replay.
Online execution invokes the verifier selected for each instance, whereas
cached replay uses verifier scores computed previously. Cached replay
retains the corresponding measured verifier latency rather than score-lookup
time.}
\label{tab:live}
\begin{tabular}{@{}llrrrrrr@{}}
\toprule
Protocol & Evaluation mode
& AUROC & AUPRC & BAcc & F1 & ms & HV \\
\midrule

A & Online execution
& 0.7923 & 0.7833 & 0.7189 & 0.6577 & 112.5 & 0.5188 \\

A & Cached replay
& 0.7933 & 0.7838 & 0.7195 & 0.6586 & 112.5 & 0.5206 \\

\addlinespace
B & Online execution
& 0.8220 & 0.8351 & 0.7419 & 0.7093 & 106.1 & 0.5757 \\

B & Cached replay
& 0.8226 & 0.8352 & 0.7415 & 0.7089 & 106.1 & 0.5766 \\

\bottomrule
\end{tabular}
\end{table}

To verify that the cached-score experiments faithfully reflect deployment,
we re-execute \ours{} end to end, invoking only the verifier selected for
each instance. Table~\ref{tab:live} compares this online execution
with cached-score replay, where previously computed verifier outputs are used
but their measured inference latency is retained.

The two evaluation modes agree closely. Under Protocol~A, AUROC is $0.7923$
for online execution versus $0.7933$ for cached replay; under Protocol~B,
the corresponding values are $0.8220$ and $0.8226$. AUPRC, balanced
accuracy, F1, and HV show similarly small differences, while latency is
identical by construction. These results confirm that the cached-score
analysis used for controlled ablations closely approximates the behavior of
the fully executed routing pipeline.

\FloatBarrier

\section{Single-Corpus Results}
\label{sec:single-corpus-results}
Latency follows the convention of the original per-corpus experiments:
\ours{} includes feature extraction, routing, and calibration overhead,
whereas fixed-verifier rows report verifier-call latency. We therefore
use these tables primarily for within-corpus quality comparison rather
than direct end-to-end latency comparison.

Tables~\ref{tab:pc-cogensumm}--\ref{tab:pc-unisumeval} report the complete
single-corpus results underlying the analysis in
Section~\ref{sec:single-corpus}. In each experiment, \ours{} is trained only
on the corresponding corpus training split, while the remaining systems are
evaluated as fixed verifiers. The results confirm that verifier performance and cost vary substantially across corpora, and that the advantage observed for routing on evaluation sets that combine four corpora does not consistently carry over to single-corpus evaluation.

On CoGenSumm, \ours{} reaches $0.6898$ AUROC under Protocol~B, while several
fixed verifiers obtain higher accuracy; FactCG reaches $0.7925$. On FRANK,
the gap is smaller: \ours{} reaches $0.8150$, compared with $0.8267$ for
Granite-Guardian-3.1-2B and $0.8642$ for FactKB, although the latter has
documented training exposure to FRANK. RAGTruth shows a larger separation:
\ours{} obtains $0.6214$ AUROC, while Lettuce-v2 reaches $0.6368$ and
AlignScore $0.7998$. The accompanying latency results likewise show that no
single verifier provides the same quality--cost profile across all corpora.
These detailed results reinforce our main conclusion that pre-call routing is most useful when evaluation sets combine several corpora, so that instance- and domain-dependent verifier specialization can be exploited.

\begin{table*}[t]
\centering
\scriptsize
\setlength{\tabcolsep}{3pt}
\renewcommand{\arraystretch}{1.05}
\caption{Per-corpus comparison on CoGenSumm. EfficientEval is trained
using only the CoGenSumm training split and evaluated on its test split.
The remaining systems are fixed verifiers evaluated without additional
corpus-specific fitting. Higher values are better except for latency
(\textit{ms}).}
\label{tab:pc-cogensumm}
\resizebox{\textwidth}{!}{%
\begin{tabular}{@{}lrrrrrrrrrrrr@{}}
\toprule
& \multicolumn{6}{c}{Protocol~A}
& \multicolumn{6}{c}{Protocol~B} \\
\cmidrule(lr){2-7}
\cmidrule(lr){8-13}
System
& AUROC & AUPRC & BAcc & F1 & ms & HV
& AUROC & AUPRC & BAcc & F1 & ms & HV \\
\midrule

EfficientEval
& 0.6594 & 0.5250 & 0.5995 & 0.5324 & 150.1 & 0.2709
& 0.6898 & 0.3549 & 0.6216 & 0.4074 & 99.3 & 0.3420 \\

Granite-Guardian-3.1-2B
& 0.6760 & 0.5481 & 0.6056 & 0.5161 & 148.1 & 0.2998
& 0.7690 & 0.4679 & 0.6753 & 0.4830 & 115.5
& \textbf{0.4759} \\

Lettuce-v2
& 0.5060 & 0.4053 & 0.5113 & 0.0576 & 48.7 & 0.0115
& 0.5084 & 0.2321 & 0.5080 & 0.0544 & 48.9 & 0.0160 \\

FactCC
& 0.5892 & 0.4292 & 0.5821 & 0.5749 & \textbf{30.9} & 0.1728
& 0.6459 & 0.2954 & 0.5933 & 0.3611 & \textbf{31.6} & 0.2826 \\

Qwen3-30B
& 0.6449 & 0.5633 & 0.6243 & 0.4799 & 227.4 & 0.2238
& 0.7475 & 0.4682 & 0.7143 & \textbf{0.5583} & 182.4 & 0.4047 \\

AlignScore
& 0.6339 & 0.4784 & 0.5977 & 0.5450 & 545.9 & 0.1216
& 0.7259 & 0.3803 & 0.6425 & 0.4488 & 534.6 & 0.2103 \\

FactCG
& \textbf{0.7331} & \textbf{0.6162} & \textbf{0.6729}
& \textbf{0.6033} & 273.4 & \textbf{0.3388}
& \textbf{0.7925} & 0.4914 & \textbf{0.7298}
& 0.5401 & 279.0 & 0.4217 \\

WeCheck
& 0.6949 & 0.6160 & 0.6351 & 0.5230 & 333.1 & 0.2600
& 0.7660 & \textbf{0.5277} & 0.6778 & 0.4811 & 551.3 & 0.2387 \\

FactKB
& 0.6045 & 0.4868 & 0.5586 & 0.4521 & 31.8 & 0.2024
& 0.6677 & 0.3497 & 0.6017 & 0.3822 & 32.4 & 0.3245 \\

MiniCheck-FT5
& 0.6737 & 0.5521 & 0.6310 & 0.5441 & 325.5 & 0.2343
& 0.7677 & 0.4421 & 0.7108 & 0.5268 & 337.9 & 0.3544 \\

HHEM
& 0.6081 & 0.4571 & 0.5998 & 0.5257 & 128.8 & 0.1884
& 0.5000 & 0.2200 & 0.5000 & 0.2525 & 219.7 & 0.0000 \\

\bottomrule
\end{tabular}%
}
\end{table*}

\begin{table*}[t]
\centering
\scriptsize
\setlength{\tabcolsep}{3pt}
\renewcommand{\arraystretch}{1.05}
\caption{Per-corpus comparison on FRANK. EfficientEval is trained using
only the FRANK training split and evaluated on its test split. The remaining
systems are fixed verifiers evaluated without additional corpus-specific
fitting. Superscripts indicate documented training exposure
(\textsuperscript{T}) or evaluation exposure (\textsuperscript{E}) to
FRANK. Higher values are better except for latency (\textit{ms}).}
\label{tab:pc-frank}
\resizebox{\textwidth}{!}{%
\begin{tabular}{@{}lrrrrrrrrrrrr@{}}
\toprule
& \multicolumn{6}{c}{Protocol~A}
& \multicolumn{6}{c}{Protocol~B} \\
\cmidrule(lr){2-7}
\cmidrule(lr){8-13}
System
& AUROC & AUPRC & BAcc & F1 & ms & HV
& AUROC & AUPRC & BAcc & F1 & ms & HV \\
\midrule

EfficientEval
& 0.8050 & 0.9527 & 0.7009 & 0.8503 & 101.2 & 0.5483
& 0.8150 & 0.9456 & 0.7216 & 0.7484 & 112.2 & 0.5593 \\

Granite-Guardian-3.1-2B
& 0.8287 & 0.9603 & 0.7712 & 0.8246 & 146.4 & 0.5611
& 0.8267 & 0.9513 & 0.7381 & 0.8434 & 145.3 & 0.5584 \\

Lettuce-v2
& 0.6443 & 0.9093 & 0.6420 & 0.4580 & 35.6 & 0.2784
& 0.6395 & 0.8813 & 0.6390 & 0.4527 & 34.9 & 0.2693 \\

FactCC
& 0.7223 & 0.9145 & 0.6531 & \textbf{0.8828}
& \textbf{21.2} & 0.4352
& 0.7421 & 0.9137 & 0.6645 & 0.8592
& \textbf{20.8} & 0.4742 \\

Qwen3-30B
& 0.8140 & 0.9588 & 0.7803 & 0.7987 & 232.0 & 0.4823
& 0.8120 & 0.9446 & \textbf{0.7861} & 0.7861
& 230.7 & 0.4800 \\

AlignScore$^{\mathrm{E}}$
& 0.8065 & 0.9550 & 0.7605 & 0.7991 & 215.0 & 0.4812
& 0.8086 & 0.9473 & 0.7040 & 0.8423 & 210.8 & 0.4871 \\

FactCG$^{\mathrm{E}}$
& 0.8230 & 0.9588 & 0.7571 & 0.8299 & 153.4 & 0.5469
& 0.8350 & 0.9541 & 0.7683 & 0.8159 & 149.2 & 0.5701 \\

WeCheck
& 0.8146 & 0.9569 & 0.7660 & 0.8067 & 113.9 & 0.5575
& 0.8210 & 0.9475 & 0.7726 & 0.7729 & 111.1 & 0.5708 \\

FactKB$^{\mathrm{T}}$
& \textbf{0.8655} & \textbf{0.9698} & \textbf{0.7825}
& 0.8615 & 21.3 & \textbf{0.7154}
& \textbf{0.8642} & \textbf{0.9618} & 0.7638
& 0.8622 & 20.9 & \textbf{0.7132} \\

MiniCheck-FT5$^{\mathrm{E}}$
& 0.7949 & 0.9492 & 0.7491 & 0.8030 & 182.2 & 0.4823
& 0.7868 & 0.9347 & 0.7400 & 0.7974 & 177.1 & 0.4720 \\

HHEM
& 0.7871 & 0.9457 & 0.7187 & 0.8426 & 40.3 & 0.5511
& 0.7847 & 0.9344 & 0.6704 & \textbf{0.8802}
& 39.3 & 0.5471 \\

\bottomrule
\end{tabular}%
}
\end{table*}

\begin{table*}[t]
\centering
\scriptsize
\setlength{\tabcolsep}{3pt}
\renewcommand{\arraystretch}{1.05}
\caption{Per-corpus comparison on RAGTruth. EfficientEval is trained using
only the RAGTruth training split and evaluated on its test split. The
remaining systems are fixed verifiers evaluated without additional
corpus-specific fitting. Superscripts indicate documented training exposure
(\textsuperscript{T}) or evaluation exposure (\textsuperscript{E}) to
RAGTruth. Higher values are better except for latency (\textit{ms}).}
\label{tab:pc-ragtruth}
\resizebox{\textwidth}{!}{%
\begin{tabular}{@{}lrrrrrrrrrrrr@{}}
\toprule
& \multicolumn{6}{c}{Protocol~A}
& \multicolumn{6}{c}{Protocol~B} \\
\cmidrule(lr){2-7}
\cmidrule(lr){8-13}
System
& AUROC & AUPRC & BAcc & F1 & ms & HV
& AUROC & AUPRC & BAcc & F1 & ms & HV \\
\midrule

EfficientEval
& 0.6896 & 0.5609 & 0.6814 & 0.5340 & 70.0 & 0.3527
& 0.6214 & 0.3863 & 0.6273 & 0.4102 & 66.0 & 0.2268 \\

Granite-Guardian-3.1-2B
& 0.5999 & 0.3733 & 0.5578 & 0.3351 & 153.3 & 0.1692
& 0.6214 & 0.3276 & 0.5650 & 0.2835 & 109.2 & 0.2163 \\

Lettuce-v2
& 0.6903 & 0.5622 & 0.6835 & 0.5379 & 46.2 & 0.3631
& 0.6368 & 0.3827 & 0.6338 & 0.4246 & 43.9 & 0.2615 \\

FactCC
& 0.5113 & 0.2774 & 0.5064 & 0.3725 & 34.3 & 0.0218
& 0.4873 & 0.2120 & 0.4926 & 0.2332 & 33.1 & 0.0000 \\

Qwen3-30B
& 0.6291 & 0.4763 & 0.6171 & 0.3986 & 235.9 & 0.1973
& 0.6592 & 0.4335 & 0.6426 & 0.4416 & 183.1 & 0.2601 \\

AlignScore
& 0.7449 & 0.5038 & \textbf{0.6842} & \textbf{0.5414}
& 649.4 & 0.1717
& \textbf{0.7998} & 0.4868 & \textbf{0.7418} & \textbf{0.5506}
& 650.5 & 0.2096 \\

FactCG$^{\mathrm{E}}$
& \textbf{0.7646} & \textbf{0.5755} & 0.6812 & 0.5360
& 241.4 & \textbf{0.4015}
& 0.7799 & \textbf{0.5217} & 0.6892 & 0.5092
& 233.7 & \textbf{0.4289} \\

WeCheck
& 0.6845 & 0.4508 & 0.6219 & 0.4561 & 271.9 & 0.2686
& 0.7028 & 0.4045 & 0.6313 & 0.4231 & 534.7 & 0.1888 \\

FactKB
& 0.5387 & 0.2979 & 0.5213 & 0.3495 & \textbf{33.8} & 0.0748
& 0.5561 & 0.2422 & 0.5257 & 0.2961 & \textbf{32.8} & 0.1085 \\

MiniCheck-FT5$^{\mathrm{E}}$
& 0.6791 & 0.4712 & 0.6121 & 0.4281 & 291.6 & 0.2537
& 0.7230 & 0.4744 & 0.6269 & 0.3958 & 276.7 & 0.3225 \\

HHEM$^{\mathrm{T}}$
& 0.6106 & 0.3643 & 0.5534 & 0.3675 & 121.6 & 0.1943
& 0.5000 & 0.2178 & 0.5000 & 0.1431 & 266.3 & 0.0000 \\

\bottomrule
\end{tabular}%
}
\end{table*}

\begin{table*}[t]
\centering
\scriptsize
\setlength{\tabcolsep}{3pt}
\renewcommand{\arraystretch}{1.05}
\caption{Per-corpus comparison on UniSumEval. EfficientEval is trained
using only the UniSumEval training split and evaluated on its test split.
The remaining systems are fixed verifiers evaluated without additional
corpus-specific fitting. Higher values are better except for latency
(\textit{ms}).}
\label{tab:pc-unisumeval}
\resizebox{\textwidth}{!}{%
\begin{tabular}{@{}lrrrrrrrrrrrr@{}}
\toprule
& \multicolumn{6}{c}{Protocol~A}
& \multicolumn{6}{c}{Protocol~B} \\
\cmidrule(lr){2-7}
\cmidrule(lr){8-13}
System
& AUROC & AUPRC & BAcc & F1 & ms & HV
& AUROC & AUPRC & BAcc & F1 & ms & HV \\
\midrule

EfficientEval
& 0.6724 & 0.4036 & 0.5948 & 0.3819 & 353.4 & 0.2229
& 0.6380 & 0.3816 & 0.5723 & 0.3090 & 255.8 & 0.2053 \\

Granite-Guardian-3.1-2B
& 0.6894 & 0.4263 & 0.6173 & 0.4198 & 307.9 & \textbf{0.2621}
& 0.6642 & 0.3860 & 0.5780 & 0.3368 & 147.6 & 0.2799 \\

Lettuce-v2
& 0.5168 & 0.2491 & 0.5181 & 0.2345 & 221.5 & 0.0261
& 0.5056 & 0.2560 & 0.5069 & 0.1784 & 233.1 & 0.0086 \\

FactCC
& 0.5305 & 0.2559 & 0.5175 & 0.3324 & 118.4 & 0.0538
& 0.5432 & 0.2730 & 0.5147 & 0.2849 & 127.3 & 0.0754 \\

Qwen3-30B
& \textbf{0.7005} & \textbf{0.5133} & \textbf{0.6692}
& \textbf{0.5009} & 466.1 & 0.2140
& \textbf{0.6866} & \textbf{0.4673} & \textbf{0.6522}
& \textbf{0.4731} & 232.2 & \textbf{0.2866} \\

AlignScore
& 0.6257 & 0.3393 & 0.5808 & 0.3855 & 1546.6 & 0.0000
& 0.6056 & 0.3209 & 0.5569 & 0.3105 & 1873.1 & 0.0000 \\

FactCG
& 0.6303 & 0.3940 & 0.5918 & 0.3618 & 1458.4 & 0.0000
& 0.6294 & 0.3774 & 0.5658 & 0.2875 & 2254.3 & 0.0000 \\

WeCheck
& 0.6883 & 0.4253 & 0.6037 & 0.4008 & 986.4 & 0.0051
& 0.6508 & 0.4066 & 0.5826 & 0.3760 & 1986.6 & 0.0000 \\

FactKB
& 0.5254 & 0.2561 & 0.5108 & 0.2993 & \textbf{116.5} & 0.0448
& 0.4722 & 0.2471 & 0.4873 & 0.1767 & \textbf{121.6} & 0.0000 \\

MiniCheck-FT5
& 0.6305 & 0.3163 & 0.5888 & 0.4071 & 1369.8 & 0.0000
& 0.5833 & 0.2908 & 0.5456 & 0.3389 & 1405.8 & 0.0000 \\

HHEM
& 0.5475 & 0.2746 & 0.5242 & 0.3201 & 405.9 & 0.0565
& 0.4991 & 0.2533 & 0.5000 & 0.1617 & 908.6 & 0.0000 \\

\bottomrule
\end{tabular}%
}
\end{table*}

\subsection{Pooled-Trained System Within Each Corpus}
\label{sec:pooled-within-corpus}
Table~\ref{tab:percorpus-frozen} decomposes the Protocol~B predictions of
the pooled-trained system by corpus without any corpus-specific retraining,
recalibration, or threshold selection. EfficientEval obtains pooled AUROC
$0.8226$, but its macro-average within-corpus AUROC is $0.6847$. The
corresponding macro AUROCs are $0.7320$ for Granite-Guardian-3.1-2B,
$0.7350$ for Qwen3-30B, and $0.7679$ for FactCG.

This gap reflects an important property of pooled AUROC: it includes
positive--negative pairs drawn from different corpora as well as pairs from
the same corpus. Only $20.2\%$ of the relevant pairs in Protocol~B are
within-corpus. EfficientEval reaches $0.7577$ AUROC on these same-corpus
pairs and $0.8390$ on cross-corpus pairs. Thus, the strong pooled result partly reflects ranking across summaries from different corpora rather than uniformly stronger within-corpus ranking.

The routing policy nevertheless exhibits substantial corpus-dependent
specialization despite receiving no corpus identifier. For example, its mean
FactCC/Lettuce-v2/Granite-Guardian call shares are
$91.0/2.0/7.0\%$ on CoGenSumm,
$40.7/2.6/56.6\%$ on FRANK,
$0.3/99.7/0.0\%$ on RAGTruth, and
$28.8/48.4/22.8\%$ on UniSumEval.


\begin{table*}[t]
\centering
\small
\setlength{\tabcolsep}{3.6pt}
\renewcommand{\arraystretch}{1.05}

\caption{Per-corpus AUROC under Protocol~B, averaged over ten seeds.
Each system uses the pooled-data configuration from Table~\ref{tab:main}
and is evaluated within each corpus without corpus-specific retraining.
Pooled reports AUROC on the pooled test set, while Macro is the unweighted
mean of the four within-corpus AUROCs. The ms column reports the pooled
Protocol~B latency from Table~\ref{tab:main} as an operating-point reference.
Bold indicates the best value in each column; higher values are better
except for latency.}
\label{tab:percorpus-frozen}

\begin{tabular*}{\textwidth}{
@{}
>{\raggedright\arraybackslash}p{6.2cm}
@{\extracolsep{\fill}}
rrrrrrr
@{}
}
\toprule
System
& Pooled
& CoGenSumm
& FRANK
& RAGTruth
& UniSumEval
& Macro
& ms \\
\midrule

EfficientEval
& 0.8226
& 0.6849
& 0.8253
& 0.6377
& 0.5907
& 0.6847
& 106.1 \\

Cheap features only; no verifier called
& 0.7967
& 0.5460
& 0.7251
& 0.6162
& 0.4802
& 0.5919
& \textbf{27.3} \\

FactCC
& 0.5709
& 0.6453
& 0.7306
& 0.4749
& 0.5308
& 0.5954
& 37.6 \\

Lettuce-v2
& 0.5995
& 0.5094
& 0.6391
& 0.6342
& 0.5101
& 0.5732
& 61.6 \\

Granite-Guardian-3.1-2B
& 0.7958
& 0.7929
& \textbf{0.8440}
& 0.6216
& 0.6693
& 0.7320
& 131.8 \\

Qwen3-30B
& \textbf{0.8338}
& 0.7554
& 0.8268
& 0.6595
& \textbf{0.6984}
& 0.7350
& 211.6 \\

FactCG
& 0.7800
& \textbf{0.8148}
& 0.8419
& \textbf{0.7779}
& 0.6369
& \textbf{0.7679}
& 427.5 \\

\bottomrule
\end{tabular*}
\end{table*}

\FloatBarrier

\raggedbottom

\section{Cross-Corpus Transfer and Adaptation}
\label{sec:cross-corpus-results}

Table~\ref{tab:fewshot-curve} reports the complete target-domain adaptation
sweep underlying Section~\ref{sec:cross-corpus}. For each target corpus, the zero-shot router is
trained on the other three corpora, after which increasing fractions of the
target corpus's training data are added. All results use Protocol~B and are
averaged over ten seeds.

For each seed and budget, both policies receive the three source
training corpora and the same $k$ sampled target rows. For target-only
evaluation we select the fixed verifier by AUROC on those $k$ rows when
they include at least five examples of each class. Otherwise we select on
the source training rows. For the mixed workload we select on the combined
source and sampled target rows. Selection uses training labels only.
Table~\ref{tab:w1-labels-full} reports both test settings for all ten label budgets.

The adaptation behavior is strongly corpus dependent. FRANK transfers well
without target-domain data, starting at $0.8333$ AUROC, and additional
training data provides no consistent improvement. CoGenSumm shows moderate
zero-shot transfer ($0.6516$) and reaches its best AUROC in the sweep at
$0.6876$ with 40\% target-domain data. In contrast, UniSumEval and RAGTruth
start close to chance, at $0.5369$ and $0.5430$, respectively. UniSumEval
improves gradually to $0.5923$ with the full target training split, whereas
RAGTruth improves rapidly, reaching $0.6334$ with 20\% of its target data
and remaining near $0.64$ thereafter.

These results show that target-domain supervision can substantially improve
weak cross-corpus routing, but its value and sample efficiency vary across
datasets. In particular, strong zero-shot performance on FRANK does not imply
uniform transfer to other corpora, while the RAGTruth results show that a
relatively small amount of in-domain data can recover much of the attainable
adaptation gain.


\begin{table*}[t]
\centering
\scriptsize
\setlength{\tabcolsep}{3pt}
\renewcommand{\arraystretch}{0.98}

\caption{Full target-domain adaptation sweep under Protocol~B, averaged
over ten random seeds. The zero-shot router is trained on the other three
corpora; increasing shares of the target corpus's training split are then
added. Target share denotes the percentage of available target-domain
training data, and $k$ is the corresponding number of target-domain
training instances. Latency in this analysis follows the original adaptation experiment and
includes the selected verifier call and feature extraction, but not the
complete routing overhead; it is therefore not directly comparable to the
end-to-end latency in Table~\ref{tab:main}.}
\label{tab:fewshot-curve}

\begin{tabular*}{\textwidth}{
@{\extracolsep{\fill}}
lrrrrrrr
@{}
}
\toprule
Target share & $k$ & AUROC & AUPRC & BAcc & F1 & ms & HV \\
\midrule


\multicolumn{8}{@{}l}{\textit{FRANK}} \\

\quad $0\%$
& 0 & 0.8333 & 0.9572 & 0.7709 & 0.7822 & 142.3 & 0.5717 \\

\quad $5\%$
& 33 & 0.8358 & 0.9579 & 0.7675 & 0.8093 & 144.6 & 0.5745 \\

\quad $10\%$
& 67 & 0.7907 & 0.9468 & 0.7428 & 0.7557 & 122.6 & 0.5101 \\

\quad $20\%$
& 134 & 0.8392 & 0.9588 & 0.7631 & 0.7649 & 146.0 & 0.5793 \\

\quad $30\%$
& 201 & 0.8194 & 0.9523 & 0.7577 & 0.7693 & 107.0 & 0.5704 \\

\quad $40\%$
& 268 & 0.8311 & 0.9561 & 0.7659 & 0.7663 & 125.9 & 0.5788 \\

\quad $50\%$
& 334 & 0.8285 & 0.9551 & 0.7641 & 0.8028 & 122.0 & 0.5769 \\

\quad $70\%$
& 468 & 0.8247 & 0.9532 & 0.7700 & 0.8023 & 106.1 & 0.5804 \\

\quad $85\%$
& 569 & 0.8268 & 0.9539 & 0.7440 & 0.8025 & 102.6 & 0.5866 \\

\quad $100\%$
& 669 & 0.8252 & 0.9536 & 0.6971 & 0.8252 & 89.9 & 0.5919 \\


\addlinespace[3pt]
\multicolumn{8}{@{}l}{\textit{CoGenSumm}} \\

\quad $0\%$
& 0 & 0.6516 & 0.3515 & 0.5780 & 0.2835 & 50.4 & 0.2878 \\

\quad $5\%$
& 27 & 0.6123 & 0.3199 & 0.5599 & 0.2769 & 42.6 & 0.2150 \\

\quad $10\%$
& 54 & 0.6453 & 0.3383 & 0.5680 & 0.3130 & 41.2 & 0.2786 \\

\quad $20\%$
& 107 & 0.6643 & 0.3553 & 0.5738 & 0.3309 & 43.2 & 0.3143 \\

\quad $30\%$
& 160 & 0.6837 & 0.3647 & 0.5863 & 0.3186 & 44.7 & 0.3510 \\

\quad $40\%$
& 214 & 0.6876 & 0.3689 & 0.5883 & 0.3380 & 45.2 & 0.3583 \\

\quad $50\%$
& 268 & 0.6477 & 0.3333 & 0.5799 & 0.2896 & 42.7 & 0.2827 \\

\quad $70\%$
& 374 & 0.6674 & 0.3644 & 0.5944 & 0.3549 & 50.1 & 0.3181 \\

\quad $85\%$
& 455 & 0.6864 & 0.3752 & 0.6091 & 0.3875 & 51.7 & 0.3536 \\

\quad $100\%$
& 535 & 0.6798 & 0.3617 & 0.5812 & 0.3350 & 42.6 & 0.3443 \\


\addlinespace[3pt]
\multicolumn{8}{@{}l}{\textit{UniSumEval}} \\

\quad $0\%$
& 0 & 0.5369 & 0.2797 & 0.5196 & 0.3267 & 228.9 & 0.0570 \\

\quad $5\%$
& 54 & 0.5427 & 0.2982 & 0.5185 & 0.3439 & 210.0 & 0.0675 \\

\quad $10\%$
& 109 & 0.5655 & 0.3173 & 0.5231 & 0.3444 & 206.4 & 0.1039 \\

\quad $20\%$
& 218 & 0.5571 & 0.3214 & 0.5160 & 0.3475 & 206.9 & 0.0905 \\

\quad $30\%$
& 327 & 0.5660 & 0.3247 & 0.5200 & 0.3502 & 202.6 & 0.1052 \\

\quad $40\%$
& 436 & 0.5606 & 0.3264 & 0.5136 & 0.3375 & 200.1 & 0.0969 \\

\quad $50\%$
& 544 & 0.5689 & 0.3316 & 0.5284 & 0.3242 & 202.9 & 0.1098 \\

\quad $70\%$
& 762 & 0.5832 & 0.3561 & 0.5395 & 0.3309 & 196.8 & 0.1337 \\

\quad $85\%$
& 926 & 0.5823 & 0.3507 & 0.5443 & 0.3331 & 199.3 & 0.1318 \\

\quad $100\%$
& 1,089 & 0.5923 & 0.3598 & 0.5522 & 0.3135 & 201.2 & 0.1475 \\


\addlinespace[3pt]
\multicolumn{8}{@{}l}{\textit{RAGTruth}} \\

\quad $0\%$
& 0 & 0.5430 & 0.2717 & 0.5078 & 0.1909 & 83.8 & 0.0788 \\

\quad $5\%$
& 149 & 0.5979 & 0.3144 & 0.5391 & 0.2026 & 103.1 & 0.1757 \\

\quad $10\%$
& 298 & 0.6131 & 0.3342 & 0.5459 & 0.2140 & 100.9 & 0.2034 \\

\quad $20\%$
& 597 & 0.6334 & 0.3677 & 0.5847 & 0.3010 & 87.2 & 0.2435 \\

\quad $30\%$
& 895 & 0.6396 & 0.3831 & 0.6254 & 0.4074 & 63.4 & 0.2615 \\

\quad $40\%$
& 1,193 & 0.6381 & 0.3879 & 0.6319 & 0.4210 & 55.1 & 0.2610 \\

\quad $50\%$
& 1,492 & 0.6358 & 0.3786 & 0.6326 & 0.4224 & 53.4 & 0.2570 \\

\quad $70\%$
& 2,088 & 0.6378 & 0.3751 & 0.6338 & 0.4246 & 52.6 & 0.2611 \\

\quad $85\%$
& 2,536 & 0.6377 & 0.3791 & 0.6349 & 0.4268 & 52.1 & 0.2611 \\

\quad $100\%$
& 2,983 & 0.6380 & 0.3773 & 0.6349 & 0.4268 & 52.0 & 0.2616 \\

\bottomrule
\end{tabular*}
\end{table*}

\begin{table*}[t]
\centering
\scriptsize
\setlength{\tabcolsep}{4pt}
\caption{Adapting \ours{} versus selecting a fixed verifier with the
same labeled target examples under Protocol~B, averaged over ten seeds. Share
is the percentage of the target corpus's training split that is labeled, and
$k$ is the number of labeled target examples. Both policies also use the three
source corpora. \ours{} is the leave-one-corpus-out router adapted with the
$k$ examples, as in Table~\ref{tab:fewshot-curve}; the fixed verifier is the
single verifier, among all 15 candidates, with the highest AUROC on the
labeled data available to it. Target corpus only evaluates on the target
corpus's test split. Four-corpus mixture evaluates on the pooled test splits
of all four corpora. AUROC is the mean test AUROC; ms is the mean latency per
summary in milliseconds, following the latency convention of
Table~\ref{tab:fewshot-curve}. The two settings correspond to a workload of the
target corpus alone and a workload that mixes all four corpora.}
\label{tab:w1-labels-full}
\begin{tabular}{@{}llr rrrr rrrr@{}}
\toprule
& & & \multicolumn{4}{c}{Target corpus only} & \multicolumn{4}{c}{Four-corpus mixture} \\
\cmidrule(lr){4-7}\cmidrule(l){8-11}
& & & \multicolumn{2}{c}{\ours{}} & \multicolumn{2}{c}{Fixed verifier} & \multicolumn{2}{c}{\ours{}} & \multicolumn{2}{c}{Fixed verifier} \\
\cmidrule(lr){4-5}\cmidrule(lr){6-7}\cmidrule(lr){8-9}\cmidrule(l){10-11}
Target corpus & Share & $k$ & AUROC & ms & AUROC & ms & AUROC & ms & AUROC & ms \\
\midrule
FRANK & 0\% & 0 & 0.833 & 142 & 0.846 & 149 & 0.802 & 119 & 0.782 & 428 \\
 & 5\% & 33 & 0.836 & 145 & 0.850 & 179 & 0.805 & 121 & 0.782 & 428 \\
 & 10\% & 67 & 0.791 & 123 & 0.836 & 158 & 0.779 & 108 & 0.782 & 428 \\
 & 20\% & 134 & 0.839 & 146 & 0.856 & 80 & 0.808 & 122 & 0.782 & 428 \\
 & 30\% & 201 & 0.819 & 107 & 0.884 & 21 & 0.805 & 97 & 0.782 & 428 \\
 & 40\% & 268 & 0.831 & 126 & 0.878 & 42 & 0.808 & 109 & 0.792 & 468 \\
 & 50\% & 334 & 0.829 & 122 & 0.884 & 21 & 0.809 & 106 & 0.805 & 521 \\
 & 70\% & 468 & 0.825 & 106 & 0.884 & 21 & 0.816 & 96 & 0.815 & 562 \\
 & 85\% & 569 & 0.827 & 103 & 0.884 & 21 & 0.821 & 94 & 0.815 & 562 \\
 & 100\% & 669 & 0.825 & 90 & 0.884 & 21 & 0.823 & 86 & 0.815 & 562 \\
\addlinespace[2pt]
CoGenSumm & 0\% & 0 & 0.652 & 50 & 0.769 & 535 & 0.817 & 88 & 0.815 & 562 \\
 & 5\% & 27 & 0.612 & 43 & 0.799 & 404 & 0.817 & 85 & 0.815 & 562 \\
 & 10\% & 54 & 0.645 & 41 & 0.769 & 394 & 0.819 & 83 & 0.815 & 562 \\
 & 20\% & 107 & 0.664 & 43 & 0.803 & 372 & 0.822 & 86 & 0.815 & 562 \\
 & 30\% & 160 & 0.684 & 45 & 0.764 & 497 & 0.823 & 87 & 0.815 & 562 \\
 & 40\% & 214 & 0.688 & 45 & 0.813 & 361 & 0.823 & 88 & 0.815 & 562 \\
 & 50\% & 268 & 0.648 & 43 & 0.800 & 464 & 0.816 & 85 & 0.815 & 562 \\
 & 70\% & 374 & 0.667 & 50 & 0.804 & 415 & 0.820 & 90 & 0.815 & 562 \\
 & 85\% & 455 & 0.686 & 52 & 0.804 & 415 & 0.821 & 91 & 0.815 & 562 \\
 & 100\% & 535 & 0.680 & 43 & 0.782 & 551 & 0.822 & 86 & 0.815 & 562 \\
\addlinespace[2pt]
UniSumEval & 0\% & 0 & 0.537 & 229 & 0.620 & 1873 & 0.754 & 92 & 0.815 & 562 \\
 & 5\% & 54 & 0.543 & 210 & 0.666 & 804 & 0.765 & 86 & 0.815 & 562 \\
 & 10\% & 109 & 0.566 & 206 & 0.661 & 852 & 0.779 & 91 & 0.815 & 562 \\
 & 20\% & 218 & 0.557 & 207 & 0.678 & 797 & 0.795 & 81 & 0.815 & 562 \\
 & 30\% & 327 & 0.566 & 203 & 0.685 & 855 & 0.801 & 81 & 0.815 & 562 \\
 & 40\% & 436 & 0.561 & 200 & 0.684 & 1458 & 0.804 & 81 & 0.815 & 562 \\
 & 50\% & 544 & 0.569 & 203 & 0.672 & 1119 & 0.815 & 83 & 0.815 & 562 \\
 & 70\% & 762 & 0.583 & 197 & 0.672 & 1539 & 0.818 & 88 & 0.815 & 562 \\
 & 85\% & 926 & 0.582 & 199 & 0.658 & 1803 & 0.814 & 88 & 0.815 & 562 \\
 & 100\% & 1,089 & 0.592 & 201 & 0.656 & 1987 & 0.822 & 87 & 0.815 & 562 \\
\addlinespace[2pt]
RAGTruth & 0\% & 0 & 0.543 & 84 & 0.664 & 183 & 0.767 & 106 & 0.834 & 212 \\
 & 5\% & 149 & 0.598 & 103 & 0.781 & 306 & 0.793 & 111 & 0.833 & 247 \\
 & 10\% & 298 & 0.613 & 101 & 0.790 & 514 & 0.798 & 111 & 0.817 & 527 \\
 & 20\% & 597 & 0.633 & 87 & 0.789 & 275 & 0.805 & 107 & 0.815 & 562 \\
 & 30\% & 895 & 0.640 & 63 & 0.789 & 275 & 0.810 & 90 & 0.815 & 562 \\
 & 40\% & 1,193 & 0.638 & 55 & 0.789 & 275 & 0.818 & 85 & 0.815 & 562 \\
 & 50\% & 1,492 & 0.636 & 53 & 0.787 & 234 & 0.820 & 85 & 0.815 & 562 \\
 & 70\% & 2,088 & 0.638 & 53 & 0.787 & 234 & 0.822 & 86 & 0.815 & 562 \\
 & 85\% & 2,536 & 0.638 & 52 & 0.787 & 234 & 0.821 & 86 & 0.815 & 562 \\
 & 100\% & 2,983 & 0.638 & 52 & 0.787 & 234 & 0.823 & 87 & 0.815 & 562 \\
\bottomrule
\end{tabular}
\end{table*}

\FloatBarrier

\section{Corpus-Mixture Sensitivity}
\label{sec:mixture-sensitivity}

Table~\ref{tab:mixture-full} examines whether the pooled results depend
on the corpus composition of the evaluation stream. We compare the natural
test-set proportions with uniform corpus weighting. The relative ordering
of systems changes under reweighting, confirming that quality--cost
comparisons depend on the corpus composition of the evaluation set.

For each weighting scheme, we reconstruct a pooled test set by sampling
summaries with replacement to the original pooled-test size. We use 50
resampled mixtures per setting and average over ten routing seeds within
each draw. Natural weighting preserves the observed corpus proportions,
whereas uniform weighting assigns one quarter of the sampled summaries
to each corpus.


\begin{table*}[t]
\centering
\fontsize{6.2pt}{6.7pt}\selectfont
\setlength{\tabcolsep}{1.8pt}
\renewcommand{\arraystretch}{0.97}

\caption{Expanded corpus-mixture results for all sixteen systems.
Natural weighting preserves
the test-set corpus proportions, whereas equal weighting assigns the same
weight to each corpus. Higher values are better except for latency (\textit{ms}).}
\label{tab:mixture-full}

\begin{tabular*}{\textwidth}{
@{}
>{\raggedright\arraybackslash}p{5.25cm}
@{\extracolsep{\fill}}
rrrrrrrrrrrr
@{}
}
\toprule
& \multicolumn{6}{c}{Protocol A}
& \multicolumn{6}{c}{Protocol B} \\
\cmidrule(lr){2-7}
\cmidrule(lr){8-13}
System
& AUROC & AUPRC & BAcc & F1 & ms & HV
& AUROC & AUPRC & BAcc & F1 & ms & HV \\
\midrule

\multicolumn{13}{@{}l}{\textit{Natural test proportions}} \\

EfficientEval
& 0.7933 & 0.7838 & 0.7195 & 0.6586 & 112.5 & 0.5206
& 0.8226 & 0.8352 & 0.7415 & 0.7089 & 106.1 & 0.5766 \\

\multicolumn{13}{@{}l}{%
\quad\textit{Ten fixed verifiers reported in Table~\ref{tab:main}}} \\

\quad Granite-Guardian-3.1-2B
& 0.7402 & 0.7290 & 0.6723 & 0.5597 & 177.3 & 0.3953
& 0.7958 & 0.8194 & 0.7287 & 0.6772 & 131.8 & 0.5137 \\

\quad Lettuce-v2
& 0.6122 & 0.5575 & 0.6123 & 0.4359 & 73.7 & 0.2078
& 0.5995 & 0.5949 & 0.5999 & 0.4192 & 61.6 & 0.1868 \\

\quad FactCC
& 0.5324 & 0.4533 & 0.5161 & 0.4774 & 44.9 & 0.0618
& 0.5709 & 0.5686 & 0.5339 & 0.4534 & 37.6 & 0.1365 \\

\quad Qwen3-30B
& 0.7689 & 0.7766 & 0.7186 & 0.6331 & 273.3 & 0.3908
& 0.8338 & 0.8530 & 0.7725 & 0.7410 & 211.6 & 0.5264 \\

\quad AlignScore
& 0.7811 & 0.7652 & 0.6845 & 0.5930 & 677.3 & 0.1814
& 0.8117 & 0.8380 & 0.7306 & 0.7301 & 561.7 & 0.2732 \\

\quad FactCG
& 0.7550 & 0.7587 & 0.6985 & 0.6023 & 429.9 & 0.2907
& 0.7800 & 0.8229 & 0.7370 & 0.6788 & 427.5 & 0.3206 \\

\quad WeCheck
& 0.7334 & 0.7234 & 0.6603 & 0.5287 & 359.3 & 0.2990
& 0.7691 & 0.8086 & 0.7030 & 0.6233 & 496.0 & 0.2713 \\

\quad FactKB
& 0.6743 & 0.6903 & 0.6527 & 0.4822 & 44.5 & 0.3331
& 0.7628 & 0.8026 & 0.7173 & 0.6121 & 37.0 & 0.5062 \\

\quad MiniCheck-FT5
& 0.7012 & 0.6624 & 0.6572 & 0.5597 & 451.0 & 0.2209
& 0.7391 & 0.7622 & 0.6963 & 0.6322 & 364.0 & 0.3041 \\

\quad HHEM
& 0.6245 & 0.6084 & 0.5840 & 0.3381 & 149.6 & 0.2118
& 0.6652 & 0.6903 & 0.6190 & 0.3875 & 223.3 & 0.2566 \\

\multicolumn{13}{@{}l}{%
\quad\textit{Additional same-family variants}} \\

\quad MiniCheck-DBTA
& 0.6364 & 0.5981 & 0.5666 & 0.3261 & 473.3 & 0.1437
& 0.6774 & 0.6901 & 0.5752 & 0.2813 & 480.6 & 0.1843 \\

\quad Granite-Guardian-3.2-3B-A800M
& 0.6637 & 0.6448 & 0.6181 & 0.4357 & 243.9 & 0.2476
& 0.7550 & 0.7599 & 0.6463 & 0.4877 & 263.9 & 0.3754 \\

\quad Granite-Guardian-3.2-8B
& 0.6703 & 0.6871 & 0.6569 & 0.4918 & 1011.3 & 0.0000
& 0.6339 & 0.7471 & 0.5351 & 0.5982 & 690.0 & 0.0830 \\

\quad Granite-4.1-3B
& 0.6189 & 0.5487 & 0.5755 & 0.5086 & 448.8 & 0.1310
& 0.4749 & 0.5308 & 0.4611 & 0.5038 & 376.8 & 0.0000 \\

\quad Qwen3-30B (judge prompt)
& 0.7639 & 0.7512 & 0.7190 & 0.6296 & 642.7 & 0.1886
& 0.8150 & 0.8124 & 0.7592 & 0.6999 & 600.9 & 0.2515 \\

\addlinespace[3pt]
\multicolumn{13}{@{}l}{\textit{Equal corpus weighting}} \\

EfficientEval
& 0.7611 & 0.7491 & 0.6781 & 0.6203 & 112.5 & 0.4634
& 0.7578 & 0.6968 & 0.6915 & 0.5999 & 106.1 & 0.4609 \\

\multicolumn{13}{@{}l}{%
\quad\textit{Ten fixed verifiers reported in Table~\ref{tab:main}}} \\

\quad Granite-Guardian-3.1-2B
& 0.7381 & 0.7207 & 0.6707 & 0.5766 & 177.3 & 0.3918
& 0.7579 & 0.6874 & 0.6912 & 0.5952 & 131.8 & 0.4479 \\

\quad Lettuce-v2
& 0.5801 & 0.5189 & 0.5810 & 0.3793 & 73.7 & 0.1483
& 0.5743 & 0.4329 & 0.5749 & 0.3652 & 61.6 & 0.1395 \\

\quad FactCC
& 0.5501 & 0.4720 & 0.5229 & 0.4784 & 44.9 & 0.0957
& 0.5717 & 0.4263 & 0.5322 & 0.3801 & 37.6 & 0.1379 \\

\quad Qwen3-30B
& 0.7625 & 0.7672 & 0.7148 & 0.6394 & 273.3 & 0.3815
& 0.7915 & 0.7429 & 0.7390 & 0.6662 & 211.6 & 0.4596 \\

\quad AlignScore
& 0.7603 & 0.7450 & 0.6717 & 0.5850 & 677.3 & 0.1680
& 0.7690 & 0.7081 & 0.6934 & 0.6265 & 561.7 & 0.2358 \\

\quad FactCG
& 0.7448 & 0.7496 & 0.6878 & 0.5846 & 429.9 & 0.2791
& 0.7637 & 0.7203 & 0.7052 & 0.6043 & 427.5 & 0.3019 \\

\quad WeCheck
& 0.7363 & 0.7290 & 0.6595 & 0.5262 & 359.3 & 0.3027
& 0.7479 & 0.6962 & 0.6726 & 0.5466 & 496.0 & 0.2499 \\

\quad FactKB
& 0.6717 & 0.6857 & 0.6479 & 0.4733 & 44.5 & 0.3281
& 0.7029 & 0.6586 & 0.6587 & 0.4874 & 37.0 & 0.3907 \\

\quad MiniCheck-FT5
& 0.6948 & 0.6460 & 0.6513 & 0.5580 & 451.0 & 0.2139
& 0.7174 & 0.6004 & 0.6628 & 0.5520 & 364.0 & 0.2765 \\

\quad HHEM
& 0.6122 & 0.6001 & 0.5777 & 0.3176 & 149.6 & 0.1907
& 0.6134 & 0.5342 & 0.5841 & 0.2885 & 223.3 & 0.1762 \\

\multicolumn{13}{@{}l}{%
\quad\textit{Additional same-family variants}} \\

\quad MiniCheck-DBTA
& 0.6190 & 0.5893 & 0.5622 & 0.3139 & 473.3 & 0.1253
& 0.6516 & 0.5397 & 0.5563 & 0.2214 & 480.6 & 0.1574 \\

\quad Granite-Guardian-3.2-3B-A800M
& 0.6658 & 0.6378 & 0.6119 & 0.4315 & 243.9 & 0.2507
& 0.7098 & 0.6088 & 0.6202 & 0.4234 & 263.9 & 0.3089 \\

\quad Granite-Guardian-3.2-8B
& 0.6616 & 0.6826 & 0.6552 & 0.4952 & 1011.3 & 0.0000
& 0.6305 & 0.6290 & 0.5218 & 0.5157 & 690.0 & 0.0809 \\

\quad Granite-4.1-3B
& 0.5862 & 0.5192 & 0.5542 & 0.5017 & 448.8 & 0.0950
& 0.4504 & 0.3681 & 0.4500 & 0.4376 & 376.8 & 0.0000 \\

\quad Qwen3-30B (judge prompt)
& 0.7599 & 0.7431 & 0.7161 & 0.6300 & 642.7 & 0.1857
& 0.7940 & 0.7006 & 0.7350 & 0.6489 & 600.9 & 0.2347 \\

\bottomrule
\end{tabular*}
\end{table*}

\FloatBarrier

\section{Routing-Pool Selection and Sensitivity}
\label{sec:pool-provenance}

\subsection{Exhaustive Pool Selection}

We select the verifier action space using only the Protocol~B training and
validation data. Starting from 15 candidate verifier configurations, we
enumerate all $\binom{15}{2}=105$ two-member and
$\binom{15}{3}=455$ three-member pools. Pools containing verifier failures
on required examples are excluded from the corresponding comparison.

For each pool size and latency budget
$\{100,150,200,250,300,400,600\}$\,ms, we retain the candidate with the
highest validation AUROC subject to the latency constraint. Budget-level
finalists are then compared using a joint quality--cost criterion based on
validation quality and serving latency.

No Protocol~B test labels, verifier scores, latencies, or evaluation results
are used during this selection procedure. The resulting action space is
\{FactCC, Lettuce-v2, Granite-Guardian-3.1-2B\}, which is frozen before
final evaluation.

\subsection{Final Selected Pool}

The selected three-verifier pool combines a lightweight classifier
(FactCC), a span-oriented detector (Lettuce-v2), and a generative verifier
(Granite-Guardian-3.1-2B), providing complementary quality--cost profiles.
After the pool is fixed, the final router components are trained and
validated according to Appendix~\ref{sec:setup}. On the Protocol~B test
split, the resulting system achieves $0.8226$ AUROC at $106.1$\,ms, as
reported in Table~\ref{tab:main}.

\subsection{Alternative Greedy Selection Sensitivity}

As an additional sensitivity analysis, we consider greedy forward selection
using only training and validation data. This alternative rule is not used
to define the main action space; it is included only to examine sensitivity
to the pool-construction procedure.

\begin{table*}[t]
\centering
\scriptsize
\setlength{\tabcolsep}{2.2pt}
\renewcommand{\arraystretch}{1.08}
\caption{Alternative greedy pool-selection sensitivity.
Greedy forward selection uses only the Protocol~B training and validation
data; test data are used only after each candidate pool has been fixed.
This analysis uses a different selection rule from the exhaustive,
latency-constrained procedure used to select the main routing pool.
Greedy rows are cumulative, and $k$ denotes pool size. The final row reports
the three-verifier pool used in the main experiments for reference.}
\label{tab:pool-sensitivity}
\begin{tabular}{
@{}
>{\raggedright\arraybackslash}p{5.2cm}
rrrrrrrrrrrrr
@{}
}
\toprule
& &
\multicolumn{6}{c}{Protocol~A}
& \multicolumn{6}{c}{Protocol~B} \\
\cmidrule(lr){3-8}
\cmidrule(lr){9-14}
Verifier(s) added
& $k$
& AUROC & AUPRC & BAcc & F1 & ms & HV
& AUROC & AUPRC & BAcc & F1 & ms & HV \\
\midrule

\multicolumn{14}{@{}l}{%
\textit{Cumulative greedy pools selected using training and validation data}
} \\

\quad $+$ AlignScore
& 1
& 0.7811 & 0.7652 & 0.6845 & 0.5930 & 710.5 & 0.1628
& 0.8117 & 0.8380 & 0.7306 & 0.7301 & 588.9 & 0.2562 \\

\quad $+$ Lettuce-v2
& 2
& 0.7833 & 0.7693 & 0.6943 & 0.6117 & 670.6 & 0.1866
& 0.8069 & 0.8370 & 0.7332 & 0.7285 & 524.4 & 0.2919 \\

\quad $+$ Granite-Guardian-3.2-3B-A800M
& 3
& 0.7829 & 0.7694 & 0.6940 & 0.6129 & 624.1 & 0.2127
& 0.8071 & 0.8368 & 0.7346 & 0.7294 & 421.2 & 0.3554 \\

\quad $+$ FactKB; Granite-4.1-3B
& 5
& 0.7801 & 0.7708 & 0.6937 & 0.5861 & 477.7 & 0.2926
& 0.8055 & 0.8364 & 0.7336 & 0.7323 & 394.5 & 0.3700 \\

\quad $+$ FactCC; HHEM; MiniCheck-DBTA
& 8
& 0.7798 & 0.7699 & 0.6931 & 0.5861 & 471.3 & 0.2959
& 0.8053 & 0.8361 & 0.7335 & 0.7311 & 397.4 & 0.3679 \\

\quad $+$ MiniCheck-FT5; Granite-Guardian-3.1-2B; Qwen3-30B
& 11
& 0.7912 & 0.7840 & 0.7069 & 0.6115 & 235.4 & 0.4453
& 0.8168 & 0.8430 & 0.7428 & 0.7359 & 328.9 & 0.4251 \\

\quad $+$ WeCheck; Granite-Guardian-3.2-8B; Qwen3-30B
(judge prompt); FactCG
& 15
& 0.7916 & 0.7852 & 0.7103 & 0.6190 & 248.5 & 0.4382
& 0.8147 & 0.8388 & 0.7514 & 0.7061 & 442.7 & 0.3508 \\

\addlinespace[3pt]
\multicolumn{14}{@{}l}{\textit{Verifier pool frozen for the main experiments}} \\

\quad FactCC; Lettuce-v2; Granite-Guardian-3.1-2B
& 3
& 0.7933 & 0.7838 & 0.7195 & 0.6586 & 112.5 & 0.5206
& 0.8226 & 0.8352 & 0.7415 & 0.7089 & 106.1 & 0.5766 \\

\bottomrule
\end{tabular}
\end{table*}

\end{document}